\pdfoutput=1
\documentclass[runningheads]{llncs}

\usepackage[T1]{fontenc}
\usepackage{amsmath}
\usepackage{graphicx}
\usepackage{color}
\usepackage{hyperref}
\usepackage{bookmark}
\hypersetup{bookmarksdepth=3,bookmarksnumbered}
\usepackage{comment}
\usepackage{pdfpages}

\newif\ifanonymous
\anonymousfalse
\newcommand{\artcite}[1]{\ifanonymous~\cite{anon2026artifacts}\else~\cite{#1}\fi}
\newcommand{\supcite}{\ifanonymous~\cite{anon2026artifacts}\else~\cite{misitano2026supplement}\fi}
\newcommand{\brbcite}{\ifanonymous~\cite{anon2026artifacts}\else~\cite{misitano2026desdeobrb}\fi}

\begin{document}

\title{Ask Before You Guess: Using Belief Rule Bases of Expert Knowledge to Warm Start EMO}
\titlerunning{Ask Before You Guess}

\ifanonymous
    \author{Anonymous Author(s)}
    \authorrunning{Anonymous}
    \institute{Anonymised for review}
\else
    \author{Giovanni Misitano\inst{1}\orcidID{0000-0002-4673-7388}}
    \authorrunning{G. Misitano}
    \institute{Faculty of Information Technology, University of Jyväskylä, P.O. Box 35 (Agora), 40014, University of Jyväskylä, Finland
        \email{giovanni.a.misitano@jyu.fi}}
\fi

\maketitle
\begin{abstract}
    Evolutionary multiobjective optimization (EMO) methods often start from a
    random population, assuming minimal prior knowledge on the problem being
    solved. However, in some cases, an expert with rich knowledge on the problem
    is available. For instance, an engineer who modeled the problem knows from
    past attempts which way each variable pushes each output, which designs
    fail, and what to change first when they do. We propose a semi-structured
    interview that can be used to elicit this knowledge from an engineer. The
    answers are then turned into a belief rule base that carries the information
    as beliefs with explicit ignorance.  The rule base then warm starts an EMO
    method by walking an initial population to a promising region in the search
    space without any evaluations of the problem being solved. We validate the
    warm start with a simulated engineer answering the interview. Assuming a
    limited evaluation budget, we show the warm start provides a significant
    search boost on most of the twelve engineering problems we consider across
    three EMO methods.  After an EMO method is done, the same rule base also
    reads the final population back to the engineer. The read shows the
    engineer, in the vocabulary they gave during the interview, whether their
    knowledge matches the found non-dominated solutions, where it differs, and
    where it provides new information the engineer never stated. This
    information could be used to validate the optimization model and find
    defects that have been overlooked.

\end{abstract}

\section{Introduction}
\label{sec:introduction}

Evolutionary multiobjective optimization (EMO) methods~\cite{branke2008dagstuhl}
are often applied to black-box problems, where the objective functions and
constraints are evaluated by simulations or other computationally expensive
models, and the number of evaluations available is assumed to be
small~\cite{chugh2019survey}. Typically, an EMO method is started from a random
population. The early generations spend evaluations to find the feasible region
of the problem and a rough shape of the trade-offs between the objectives.  By
treating a problem as a black box, we assume little to no knowledge about the
problem before solving it. This is arguably true when it comes to the analytical
properties of the model. However, we assume that in practical settings various
experts are often available who possess valuable information about the problem
and its properties, albeit qualitative and uncertain in nature.

We presume a setting where an engineer is available. We treat an engineer as an
expert, who has participated in the modeling of a problem, and has had past
experiences utilizing the model to evaluate, e.g., different designs.  Engineers
know from experience which way variables push each output, which designs tend to
fail, and what to change first when they do. We do not assume an engineer to
remember all past designs exactly; we rely on the intuition they have built.
Hence, the knowledge is assumed to be uncertain, and expressed
verbally in ballpark numbers. Currently, there is a severe lack of systematic
approaches for exploiting such knowledge in EMO methods.

Both the EMO and multiple criteria decision making (MCDM) communities have
approaches of eliciting information from a person, but this information is
nearly always a type of preference used to (partially) order non-dominated
solutions. The engineer we consider is not a decision maker, and there may not
be a decision maker at all during the modelling and solving of the problem. The
engineer has knowledge about how the problem behaves, and this knowledge is the
same regardless of what anybody later prefers.  What the engineer knows is
precisely what an EMO method lacks when it starts:\ where the feasible region
lies, and which way the objectives improve. Capturing this knowledge would allow
warm starting EMO methods. Existing work on initializing the population in
EMO~\cite{gong2025initialization} relies on quasi-random
designs~\cite{maaranen2004quasi}, evaluated points~\cite{friedrich2015seeding},
or rules learned from data~\cite{ghosh2023innovization}. These approaches spend
evaluations of the problem or require data to exist beforehand. The warm start
we propose spends no evaluations and reads no data:\ it uses only knowledge
stated in words by an expert, accounting for its uncertain nature. The expert's
knowledge was of course built on designs evaluated earlier, as any experience
is, but those lie outside the optimization.  To the best of our knowledge, this
is the first approach proposed to capture expert information through a
semi-structured interview to warm start EMO methods. We propose and explore it
as one way of taking expert knowledge into account in EMO:\ the interview and
the rule base are kept generic here, and an application would add
problem-specific questions and rules.

We propose to interview the engineer with questions that concern only attempts
seen in the past for solving the problem. Namely:\ how each variable affects
each output, which designs failed, what was changed to make them work, and which
combinations of settings behaved unexpectedly. The interview does not ask for
preferences.  The answers are turned into a belief rule base, which represents
the gathered information as belief masses while also capturing
ignorance~\cite{yang2006rimer}.  We use the rule base to initialize a population
by walking it into regions of the search space the rule base expects feasible
and promising solutions to be. No problem evaluations are required to initialize
the rule base. The walked population is then used to warm start a standard EMO
method.  Beyond a better start, the rule base gives the engineer a way to
confirm that the optimization model behaves according to their knowledge. Once
the EMO method has found a set of solutions, the same rule base can read them
back to the engineer, showing which of the stated effects hold among the good
designs, which do not, and what the solutions show that the engineer never
stated during the interview. A disagreement points at the problem model, at the
engineer's understanding of it, or both.

The contributions of this paper are fourfold:\ (1) a semi-structured interview
for eliciting an engineer's knowledge of a multiobjective optimization problem,
and a belief rule base built from its answers (Section~\ref{sec:interview}); (2)
a procedure that walks an initial population off the rule base without
evaluating the problem (Section~\ref{sec:walking}); (3) an evaluation on twelve
engineering problems with three EMO methods and two population sizes, against a
cold start and against the same interview answered at random
(Sections~\ref{sec:experiment} and~\ref{sec:results}); and (4) a worked example
of reading the final population back to the engineer
(Section~\ref{sec:results}).  We provide a discussion of our work and the
results in Section~\ref{sec:discussion}, and conclude in
Section~\ref{sec:conclusions}.  All the software artifacts, including data and
workflows, used to produce the results in our work, are openly available and
fully
reproducible\artcite{misitano2026brbwarm,misitano2026desdeobrb,misitano2026supplement}.

\section{Background}
\label{sec:background}

Our approach joins two lines of work:\ belief rule bases,
developed in the decision sciences to reason with expert statements that are
uncertain and incomplete, and population initialization in EMO.
In this section, we cover both in sufficient detail, and survey some
of the related literature.

\subsection{Belief rule bases}

A belief rule base (BRB) is a set of if-then rules whose consequents are
belief distributions instead of single conclusions. Belief rule bases were introduced by Yang et al.~\cite{yang2006rimer} with the
RIMER inference methodology. A rule can spread its belief over several possible outcomes and leave part
of it unassigned, which represents ignorance. Every rule activated by an
input contributes to the conclusion in proportion to its activation, the
contributions being combined with the ER approach,
which is rooted in Dempster-Shafer theory. A belief rule has the form
\begin{equation}
    \label{eq:rule}
    R_k:\ \text{if } x_1 \text{ is } A_1^k \text{ and } \dots \text{ and } x_T \text{ is } A_T^k,
    \text{ then } \{(D_1, \beta_{1k}), \dots, (D_N, \beta_{Nk})\},
\end{equation}
where $x_1, \dots, x_T$ are the antecedent attributes, $A_i^k$ is one of the
referential values of the attribute $x_i$, such as \emph{low}, \emph{typical},
or \emph{high}, $D_1, \dots, D_N$ are the possible outcomes, and
$\beta_{jk} \geq 0$ is the belief that the outcome is $D_j$ when the rule
holds, with $\sum_{j=1}^{N} \beta_{jk} \leq 1$. When the sum is less than
one, the remaining belief is unassigned and the rule is incomplete, or
ignorant to a degree. A rule may also have a weight $\theta_k$. The belief
distribution in~\eqref{eq:rule} is what allows a rule to carry an expert's
statement given in words, such as \emph{usually}, capturing the implied
uncertainty.

Inference proceeds in two steps. Given an input, each attribute value is matched
against the referential values of its attribute, giving a degree of membership
for each. The memberships of a rule's antecedents, combined by their product and
scaled by the rule weight, give its activation weight, normalized over all
rules. Then the belief distributions of the activated
rules are combined with the ER algorithm into one belief distribution over the
outcomes, in which the unassigned belief of incomplete rules remains
unassigned:\ ignorance in the rules becomes ignorance in the conclusion. An
analytic form of the ER algorithm is due to Wang et
al.~\cite{wang2006analytic} and restated for belief rule bases by Chen et
al.~\cite{chen2011inference}. We utilize the analytic form as implemented in
\texttt{desdeo-brb}\brbcite, which follows the RIMER
framework and its training models~\cite{yang2006rimer,yang2007training} and
the inference analysis of Chen et al.~\cite{chen2011inference}.

\subsection{Evolutionary multiobjective optimization}

EMO methods approximate the Pareto optimal front of a problem with a population
of solutions evolved over generations. We utilize three methods from the
literature in our experiments:\ NSGA-II~\cite{deb2002nsga2},
NSGA-III~\cite{deb2014nsga3}, and IBEA~\cite{zitzler2004ibea}. The quality of a
population can be measured against a known reference front using different
indicators~\cite{zitzler2003assessment}.  In our work, we utilize the
hypervolume, the inverted generational distance (IGD), and the additive epsilon
indicator.

The initial population of an EMO method is typically drawn at random, spreading
the points evenly over the search space, using Latin hypercube
sampling~\cite{maaranen2004quasi}, for example. When a population is seeded
instead, the solutions used to seed it are computed by evaluating the problem,
or obtained from data that already exists. Rules have also been extracted from
the solutions rather than given to the method:\
innovization~\cite{deb2006innovization} derives design principles from a Pareto
optimal front, and Ghosh et al.~\cite{ghosh2023innovization} enforce learned
rules on the offspring. In our work, rules come from a person, and the solutions
are read against them afterwards.

Reading the solutions found by an EMO method back to a person is a matter of
explanation.  Kamath and Liu~\cite{kamath2021explainable} distinguish global,
local, contrastive, and example-based explanations in machine learning, which
Misitano and Miettinen~\cite{misitano2025explainability} adapt to interactive
multiobjective optimization, noting that the last two are rare there.

\section{From an interview to a rule base}
\label{sec:interview}

In our setting, we assume an engineer who is knowledgeable of a black-box
multiobjective optimization problem model. The engineer is a technical expert
whose main concern is the validity of the problem and finding a representative
set of non-dominated solutions, not making a decision. The engineer is assumed
to have seen multiple past designs, both working and not working, and to be able
to give ballpark estimates concerning these relative to the variables,
objectives, and constraints, and to describe simple correlations between these
using a rough vocabulary.

Based on these assumptions, we propose the interview shown in
Table~\ref{tab:questions}. It is inspired by Afsar et
al.~\cite{afsar2023structuring}, who have proposed an interview for structuring
a multiobjective optimization problem with a stakeholder; ours assumes a
problem is already modeled and focuses on how the problem behaves. An engineer
can answer the questions intuitively and from memory, and a belief rule base is able to represent these.

\begin{table}[h]
    \caption{The interview. Every question is about past attempts; the control question at the end removes any answer that depends on what the engineer wants.}
    \label{tab:questions}
    \scriptsize
    \renewcommand{\arraystretch}{1.0}
    \begin{tabular}{@{}p{0.50\textwidth}@{\hspace{16pt}}p{0.44\textwidth}@{}}
        \hline
        Question                                                                                                                                                                                         & What the rule base takes from it                                                                                       \\
        \hline
        \textbf{Vocabulary.} For each variable, what would you call low, typical and high?                                                                                                               & The three levels of each variable, at the bottom, middle and top of its range                                          \\
        \hline
        \textbf{Explored ranges.} Which ranges of each variable have you actually tried?                                                                                                                 & Where the rules hold with full belief; outside, belief fades to ignorance                                              \\
        \hline
        \textbf{Attempts.} How many designs have you evaluated, and how many of them failed?                                                                                                             & The ballpark for failure, from the share that failed                                                                   \\
        \hline
        \textbf{Single effects.} If you raise a variable a little, which outputs move, and which way? Does that hold always, usually or sometimes?                                                       & One rule per variable and level; the band from the ballpark and the direction, the mass from the word: 1.0, 0.7 or 0.4 \\
        \hline
        \textbf{Ballpark.} Of everything you evaluated, where did each output mostly land: low, middling or high?                                                                                        & The band the three levels of a variable are placed around, in the stated direction                                     \\
        \hline
        \textbf{Repair.} When a design fails, what do you change first? And second?                                                                                                                      & Trust on the failure output, discounted down the order and never below the mass of sometimes                           \\
        \hline
        \textbf{Surprises.} Which combinations of two settings behaved differently from what the single effects would suggest? Which combinations failed, or cannot be built or run, whatever they cost? & One two-condition rule each, naming only the surprising outputs, with twice the weight of a one-condition rule         \\
        \hline
        \textbf{Control.} Would any of your answers change if the client/decision maker/stakeholder cared more about one output than another?                                                            & Any answer that would change is a preference and is dropped                                                                   \\
        \hline
    \end{tabular}
\end{table}

The interview begins by eliciting vocabulary and ranges for the variables:\ what
the engineer would consider low, typical, and high.  The interview then elicits the explored ranges of the
variables, inside which the rules of the rule base apply with full belief,
fading towards ignorance outside. Next, two counts are elicited:\ approximately
how many designs the engineer has evaluated in the past, and how many of these
failed.  The engineer
is then interviewed on single effects:\ if a variable's value is raised a
little, which outputs move, and which way? And how often does that hold, in
three words:\ always, usually, sometimes. This elicits one statement per
variable and output the engineer can speak about, and failure is treated as one
more output here:\ raising a variable can make a design more or less likely to
fail. The ballpark question asks where each output mostly landed among
everything the engineer has evaluated:\ low, middling, or high. The scale is the
engineer's own. Together with the direction of a
single effect, the ballpark places the three levels of a variable around the
band:\ a variable that raises an output puts its low level one band below the
ballpark and its high level one band above it, clipped to the scale.

We assume that when a design fails, engineers tend to have an intuition on what
to change first, and the repair question asks for this implied order. The first
variable named keeps the frequency the engineer gave for its effect on failure;
each variable named after it is trusted a little less, so its belief is scaled
down by a fixed factor per rank, but never below the mass of \emph{sometimes}.
The single effects describe variables one at a time, so the interview then asks
for surprises:\ which combinations of two settings behaved differently from what
the single effects would suggest, and which combinations failed, or could not be
built or run, regardless of their cost? Each answer names two variables at one
level each, and only the outputs that surprised, with a band for each. We ask
for at most a small number of surprises (five in this paper). The interview
closes with a control question:\ would any of the answers change if a
stakeholder cared more about one output than another? An answer that would
change is a preference instead of knowledge about the problem, and it is
dropped. This aims to make the rule base preference-free by construction.

The words mean the following in the rule base. The frequency words \emph{always},
\emph{usually}, and \emph{sometimes} become belief masses of 1.0, 0.7, and 0.4,
respectively; whatever is missing from 1.0 is ignorance. The levels \emph{low},
\emph{typical}, and \emph{high} of a variable sit at the bottom, middle, and top
of its range. The bands \emph{low}, \emph{middling}, and \emph{high} of an
output are the tertiles of the values the engineer has seen. Failure is carried
on the same three-band scale, from low, a design expected to pass, to high, a
design expected to fail.

The answers become rules with one or two conditions, a condition being a
variable at one of its levels. The consequent of a rule is, for every output
the rule speaks about, a belief distribution over the three bands:\ the mass
sits on the band named, and what is left is ignorance.  For each variable and each of its three
levels, we build one rule that collects every single effect the engineer
stated for that variable:\ the band comes from the ballpark placement and the
mass from the frequency word, after the repair discount on failure. A
variable the engineer said nothing about yields no rule. Each surprise
becomes one rule with two conditions that names only the outputs that
surprised, with a mass of 1.0 when the engineer had seen the combination ten
times or more and 0.7 otherwise, and it weighs twice a one-condition rule
when both are active, being the more specific statement. To be clear about what
comes from where:\ the conditions, bands, and masses of every rule are derived
from the interview, whereas the three-level vocabulary, the masses of the
frequency words, the repair discount, the mass and weight of a surprise, and the
widths of the memberships and of the fading outside the explored ranges are
parameters fixed beforehand.

Inference of the rule base follows the analytic evidential reasoning
rule~\cite{wang2006analytic,chen2011inference} as implemented in
\texttt{desdeo-brb}\brbcite:\ a design belongs to each
level of a variable with a membership that peaks at the level and decays away
from it, the activation of a rule is the product of the memberships of its
conditions times its weight, normalized over all rules, and the activated rules
are combined into one belief distribution over the three bands per output, with
the remaining mass as ignorance. The combined belief is then multiplied by how
far inside the explored ranges the design sits, from one inside the ranges to
zero well outside them. For every output, the rule base then gives two numbers
for a design:\ an expected band position, from low to high, weighted by the
belief, and the ignorance, which is the mass not assigned to any band. Read on
the failure output, the expected position gives a feasibility test:\ a design
whose predicted failure sits past the midpoint of the scale is expected to fail.
Section~\ref{sec:walking} uses these two outputs of the rule base.

To illustrate how the answers become rules, we take the welded T-beam from our
experiments, the classical welded beam~\cite{ragsdell1976welded,deb2000welded}
with a T-shaped cross-section as formulated by Kenny et
al.~\cite{kenny2025mcwb}:\ four variables (weld height, weld length, beam
height, beam thickness), cost and deflection to be minimized, and constraints a
design can fail. Suppose an engineer who has built about a hundred T-beams, a
quarter of which failed, and remembers what they taught instead of the designs
themselves:\ cost and deflection mostly landed in their middling band, and
raising the weld height raises cost (always), lowers deflection
(sometimes), and makes failure more likely (usually). With both ballparks
middling, the rule for a high weld height reads:\ \emph{if the weld height is
    high, then cost is high (1.0), deflection is low (0.4), and failure is high
    (0.7)}, the missing masses being ignorance. Raising the beam height makes failure less
likely (usually), but the beam height is named second in the repair order,
so its rule carries failure low (0.6). A surprise, that a low beam height
with a typical beam thickness gives low deflection but fails, becomes
\emph{if the beam height is low and the beam thickness is typical, then
    deflection is low (0.7) and failure is high (0.7)}. In all, the interview in
this example has eighteen questions, and the answers give 17 rules, 12 with one
condition and 5 with two; the full transcript is in the supplementary
material\supcite.

\section{Warm starting:\ walking a population off the rule base}
\label{sec:walking}

The rule base is neither a surrogate to be optimized nor a filter to reject
designs. It gives a direction to \emph{walk}:\ each member of the initial
population is walked from a random point of the search space to where the rule
base expects the boundary of the feasible region to be, and the members are
spread over the trade-offs between the objectives.  The rule base states bands,
so directions are read off it locally:\ at the point where a walk stands, each
variable is moved a little either way, by a fixed share of its range (0.15 in
our experiments), and the difference in the expected band position gives, for
every variable and every output, a sign, that is, which way the output moves
when the variable is raised, and a pull, that is, the variable's share of the
total movement of the output.

Each member of the population is walked in three steps. First, a starting point
is drawn uniformly at random from the search space. Second, if the rule base
expects the starting point to fail, the walk moves away from failure, each
variable weighted by its pull on failure, until it reaches the first point the
rule base expects to pass, which we call the seat. Third, at the seat, the
directions are read again and the descent directions of the objectives are
combined under one weighting of the objectives. The walk then slides along the
combined direction until the last point the rule base still expects to pass, and
that point joins the population. Each slide is evaluated at 120 points along a
line across the search space. The weightings of the objectives are taken from
the lattice of Das and Dennis~\cite{das1998normal} at the finest resolution that
holds the population, thinned evenly so that every corner of the lattice is
kept, and handed to the members in a seeded order.

Outside the explored ranges the predictions carry mostly ignorance, so the walk
stays where the engineer has been. If no member finds a seat at all, the arm
falls back to the cold start's random population and records that it did so. The
walked designs become the initial population of an otherwise unchanged EMO
method, and the rule base is not consulted during the optimization run.

\section{Experimental setup}
\label{sec:experiment}

We consider the twelve engineering problems listed in Table~\ref{tab:problems},
with three to seven variables and two to five objectives, nine of which have
constraints. For each problem, a reference front was approximated once by
pooling the feasible non-dominated final solutions of NSGA-III, RVEA, and
NSGA-II run with a population size of about 1000, resolved to the lattice, for
2000 generations and three seeds each. Every indicator is computed after
normalizing the objectives by the ideal and nadir points of the reference front.

\begin{table}[t]
\centering
\caption{The problems: variables $n$, objectives $k$, and constraints $m$. All from the problem library of DESDEO~\cite{misitano2021desdeo}; every objective is minimized. The welded beam variants are the single-concept problems of Kenny et al.~\cite{kenny2025mcwb}, which extend the classical welded beam~\cite{ragsdell1976welded,deb2000welded} to different cross-sections.}
\label{tab:problems}
\scriptsize
\setlength{\tabcolsep}{4pt}
\renewcommand{\arraystretch}{1.1}
\begin{tabular}{@{}lccc@{\hspace{8pt}}lccc@{}}
\hline
Problem & $n$ & $k$ & $m$ & Problem & $n$ & $k$ & $m$ \\
\hline
Rocket injector~\cite{goel2007rocket} & 4 & 3 & 0 & Welded beam, solid & 4 & 2 & 4 \\
Crashworthiness~\cite{liao2008crashworthiness} & 5 & 3 & 0 & Welded beam, Ragsdell & 4 & 2 & 4 \\
Car side impact~\cite{jain2014nsga3ii} & 7 & 3 & 0 & Welded beam, T-beam & 4 & 2 & 5 \\
Car side impact, constrained~\cite{jain2014nsga3ii} & 7 & 3 & 10 & Welded beam, hollow & 5 & 2 & 6 \\
Four-bar truss~\cite{cheng1999center,tanabe2020re} & 4 & 2 & 0 & Welded beam, channel & 6 & 2 & 6 \\
Water resources planning~\cite{ray2001water} & 3 & 5 & 7 & Welded beam, tapered & 7 & 2 & 7 \\
\hline
\end{tabular}
\end{table}

In our study, the engineer is simulated. A history of 100 past designs stands in
for their indirect experience:\ designs are drawn uniformly from the search
space and kept while they are feasible, they are ranked by one random weighting
of the objectives, and the better half is retained; a share of the history
(30\%) is then replaced by raw attempts drawn uniformly whether or not they are
feasible, so that failure has a direction the simulated engineer can report.
Producing a history costs evaluations of the problem, about 170 objective
evaluations and more constraint checks per repetition; they stand for the
experience an engineer brings and are spent before the interview, outside the
optimizer's budget.  A single effect is claimed when the Spearman rank
correlation of the variable and the output over the history is at least 0.15 in
absolute value, with failure treated as pass or fail; the effect is said to hold
\emph{always} from 0.6, \emph{usually} from 0.35, and \emph{sometimes} below.
The other answers are read off the history likewise; the thresholds are in the
supplementary material\supcite.   As a control, we additionally simulate a
bluffer who answers the same interview at random. It makes as many claims as the
(honest) engineer and in the same places, but the direction of each effect, its
frequency word, the ballpark band, the bands of every surprise, and the repair
order are drawn by chance. The counts and the explored ranges are kept, since
they are the form of the knowledge, which the bluffer controls for. As a check
on the simulation, reported in the supplementary material\supcite, we also seed
the population directly with the feasible designs of the history the engineer
answered from, filled up with a cold draw.

We compare three arms, which differ only in their initial population:\ the
cold start draws a Latin hypercube sample of the population size, the interview arm walks the population off the honest engineer's rule base,
and the bluffing arm walks it off the bluffer's rule base. Within a repetition,
the three arms share the optimizer's random seeds. We use
NSGA-II~\cite{deb2002nsga2}, NSGA-III~\cite{deb2014nsga3}, and
IBEA~\cite{zitzler2004ibea} as implemented in DESDEO~\cite{misitano2021desdeo},
with their default settings:\ simulated binary crossover and bounded
polynomial mutation, both with a distribution index of 20 (30 for the
crossover of NSGA-III), a crossover probability of 0.9 per pair for NSGA-II
and 1.0 otherwise, and for IBEA the additive epsilon indicator with a scaling
factor of 0.05. We consider two population sizes, 105 and 42,
which are resolved for each problem to the size that the reference-vector
lattice realizes:\ 105 stays 105 on two and three objectives and becomes 126 on five, and 42
stays 42 on two objectives and becomes 45 on three and 35 on five. Every
optimizer produces one population of offspring per generation, so equal
generations mean equal evaluations. The evaluation budget is 1050 evaluations for every run, which is ten
generations at population size 105 and
25, 24, or 30 at 42 depending on the number of objectives, and each arm is run with 20 seeds per problem, optimizer, and population size.

In the population of each generation, we count only its feasible
members, with three indicators against the reference front:\ the inverted
generational distance (IGD), the hypervolume with a reference point of 1.1 on
every normalized objective, and the additive epsilon
indicator~\cite{zitzler2003assessment}. The largest attainable hypervolume is that of the front itself, which
exceeds $1.0$ on most problems. From the trajectories we read two
further quantities per repetition:\ the head start, which is the generation at
which the cold start first reaches the IGD the warm arm has in its first
generation, and whether the cold start catches up, that is, whether its IGD is
no worse than the warm arm's at some generation within the budget. For each
problem, optimizer, population size, and indicator, we compare two arms with a
paired Wilcoxon signed-rank test over the 20 seeds on the final value, and call the difference a win or a loss, by the sign of the median
difference, when it is significant at the five percent level. We then count wins and losses over the twelve problems,
without correcting the per-problem tests for the number of problems; the counts
are meant as a summary of the per-problem outcomes rather than as a single test.
Both are read on IGD; on hypervolume and epsilon the head start is within one
generation of it on every configuration, while the catch-up share depends
more on the indicator (supplementary material\supcite). Every number in this paper is produced by a released
workflow\artcite{misitano2026brbwarm}, with the versions of DESDEO and
\texttt{desdeo-brb} pinned for reproducibility.

\section{Results}
\label{sec:results}

\begin{table}[t]
\caption{Wins/losses:\ numbers of problems, out of twelve, on which one arm is significantly better/worse than another on IGD, hypervolume (HV), and additive epsilon (paired Wilcoxon signed-rank test over twenty seeds on the final population, $p < 0.05$). Head start: median generation at which the cold start reaches the interview arm's first-generation IGD, over the seeds on which it does so within the budget, hence a lower bound. Caught up: share of seeds in which the cold start is no worse than the interview arm on IGD within the budget.}
\label{tab:wins}
\scriptsize
\setlength{\tabcolsep}{3.5pt}
\begin{tabular}{@{}l@{\hspace{7pt}}ccc@{\hspace{7pt}}ccc@{\hspace{7pt}}ccc@{\hspace{7pt}}cc@{}}
\hline
 & \multicolumn{3}{c}{interview vs cold} & \multicolumn{3}{c}{bluffing vs cold} & \multicolumn{3}{c}{interview vs bluffing} & & \\
\cline{2-4}\cline{5-7}\cline{8-10}
\rule{0pt}{2.4ex} & IGD & HV & $\epsilon$ & IGD & HV & $\epsilon$ & IGD & HV & $\epsilon$ & head start & caught up \\
\hline
IBEA, 105 & 6/1 & 8/1 & 8/1 & 0/5 & 3/6 & 0/5 & 10/0 & 11/0 & 10/0 & 3 & 51\% \\
IBEA, 42 & 3/0 & 6/1 & 3/1 & 0/3 & 1/4 & 0/4 & 8/0 & 9/0 & 8/0 & 4 & 60\% \\
NSGA-II, 105 & 7/2 & 8/1 & 8/1 & 1/7 & 3/7 & 2/7 & 10/0 & 11/0 & 10/0 & 3 & 42\% \\
NSGA-II, 42 & 5/1 & 7/1 & 5/1 & 0/3 & 0/4 & 0/3 & 6/0 & 8/0 & 6/0 & 4 & 64\% \\
NSGA-III, 105 & 7/1 & 10/0 & 8/1 & 0/5 & 2/5 & 1/3 & 10/0 & 11/0 & 10/0 & 4 & 42\% \\
NSGA-III, 42 & 4/1 & 7/1 & 6/1 & 0/4 & 0/5 & 0/5 & 8/0 & 9/0 & 7/0 & 4 & 53\% \\
\hline
\end{tabular}
\end{table}

\begin{figure}[t]
    \centering
    \includegraphics[width=0.98\textwidth]{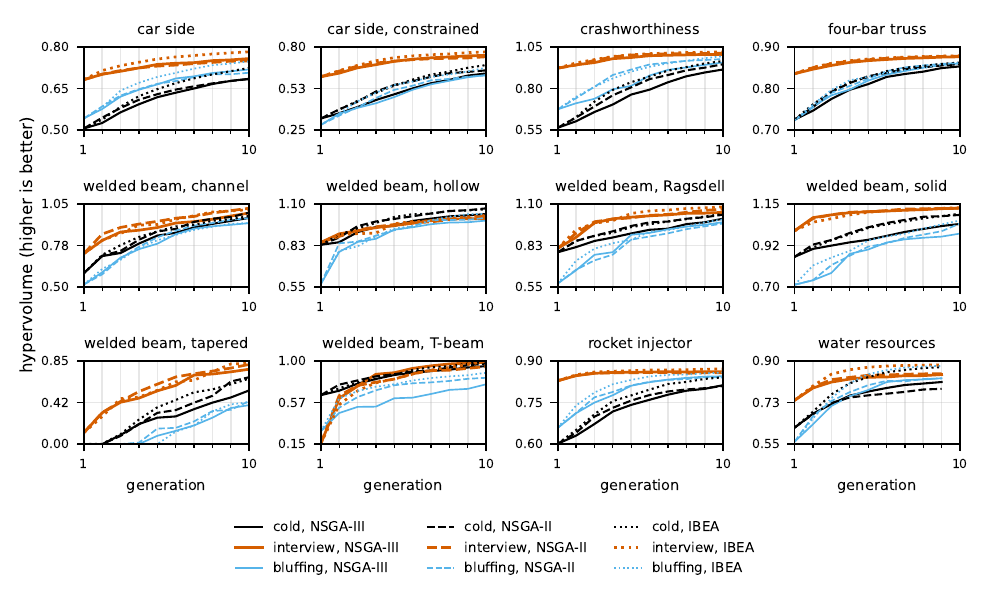}
    \caption{Median hypervolume per generation over twenty seeds for the three
        arms (colour and line weight) and the three optimizers (line style) at
        population size 105 and 1050 evaluations. Every generation costs one
        population of evaluations. The water resources problem has five
        objectives, on which the population size resolves to 126, so its runs end
        after eight generations. Per-problem outcomes are in
        Table~\ref{tab:wins} and in the supplementary material\supcite.}
    \label{fig:trajectories}
\end{figure}

Table~\ref{tab:wins} and Figure~\ref{fig:trajectories} summarize the
results; the per-problem outcomes are in the supplementary
material\supcite. At the larger population size, the interview arm is
significantly better than
the cold start on six to ten of the twelve problems per indicator with every
optimizer, and significantly worse on one or two:\ the hollow variant of the welded
beam with every optimizer, and the T-beam variant on IGD with NSGA-II. The
interview arm beats the bluffer on ten or eleven problems, with no loss.  The
median head start is three to four generations at population size 105, out of
the ten the budget allows. Within the budget, the cold start catches up on IGD
in 42 to 51 percent of the repetitions.

In Figure~\ref{fig:trajectories}, on the six problems without welded beams
and on the tapered variant, the interview arm starts at a hypervolume the
cold start reaches only after several generations, and the two then run in
parallel and slowly converge.
On 13 of the 240 pairs of problem and repetition at population size 105 (14
at 42), all on constrained problems, the bluffer's rules expected every
point the walk looked at to fail and the arm fell back to the cold start's
population (Section~\ref{sec:walking}); the honest engineer's rule base never
did.  At the smaller population size the wins fall to between three and seven of
twelve, the cold start catches up in 53 to 64 percent of the repetitions, and
the hollow variant remains the one loss.

\subsection{What the front tells the engineer}

After the search, the same rule base can be used to read the final population
back to the engineer who gave the interview. We illustrate this with the T-beam
engineer of Section~\ref{sec:interview} and the final population of one run,
NSGA-III at population size 105 after 1050 evaluations, following the four types
of explanation of Kamath and Liu~\cite{kamath2021explainable} as adapted
in~\cite{misitano2025explainability}. The four readings are one way of reading
the population back; which serves an engineer best depends on the person and
needs studies with real engineers.

The first reading is global:\ where the good designs are. The final designs occupy a part of the search space:\ the weld height runs
from 17 to 101 mm of a possible 250, the weld length from 10 to 120 mm of
300, the beam height from 126 to 250 mm, and the beam thickness from 43 to
150 mm.  The second reading is
global with example-based support:\ which of the stated effects hold among the
good designs. For each single effect the engineer stated, we compute the rank
correlation of the variable and the output over the final designs. A stated
effect is \emph{held} when the correlation has the stated sign and is at least
0.15, \emph{reversed} when it has the opposite sign, and \emph{vanished} when it
falls below the level. All seven stated effects held. The two effects of the beam height, both
stated as \emph{sometimes}, govern the front with correlations of 0.80 and
$-0.84$; the effect of the weld length, at 0.27, is the weakest. No effect
the engineer left unmentioned shapes the front.

The third reading is local:\ for every final design, the band the rule base
expected for each output is compared with the band the design falls in on the
engineer's own scale. The expected band matched the outcome on cost for 43 of the 105 designs and
on deflection for 35, and no design the rule base expected to fail was
feasible. The fourth reading is contrastive:\ one final design
against the design the engineer's knowledge would have built, that is, the seed
it was walked from. No walked seed survived the run unchanged, and the median final design
moved 0.21 of the unit cube from its seed. In the pair that moved most, the
seed was expected by the rule base to be buildable and was not, and the
optimizer raised its weld height, beam height, and beam thickness; all six
stated effects of those variables account for the move, and none is
contradicted by it.

\section{Discussion}
\label{sec:discussion}

The walk takes three things from the rule base:\ the direction to
feasibility, the direction to the boundary of the feasible region, and the
spread over the trade-offs. The bluffer keeps the third and loses the first
two, never getting ahead of the cold start.

A head start of three to four generations is a third of the budget and
nothing under a longer run.  The welded beam variants show where the interview reaches its limit. On the
tapered variant, where almost no random design is feasible, the rule base's
picture of failure is what gets the search started at all. On the hollow
variant the binding constraints relate the wall thickness to the beam's
height and width, which a one-condition rule cannot express and the five
surprises did not capture, so the walked population is no more feasible than
a random one and starts on the wrong part of the boundary.

The reading of the front is meant to validate and update the engineer's
understanding of the problem, and we argue it is a form of explainable
optimization~\cite{misitano2025explainability}:\ the rule base is an
interpretable model of what the engineer believed, and reading the final
population through it explains the solutions in the engineer's own terms, which
the global, local, contrastive, and example-based readings of
Section~\ref{sec:results} do in turn. The model being explained is the problem
as the engineer understands it, as in XLEMOO~\cite{misitano2024xlemoo}, where
the rules were learned from the search instead. Over the engineer's experience a
correlation reads as an effect, while along a front it reads as a trade-off
among designs worth building.

The limitations of this study are the following. The engineer is simulated from
a design history and answers with thresholds that a person does not have; the
interview has not yet been validated with real engineers. The history is data as
well as experience, so we checked what the interview keeps of it by seeding the
population with the history's feasible designs directly. On the six problems
without welded beams the interview beats its own data with every optimizer, and
the seeded population is no better than a cold start:\ the walk places designs
where the rule base expects the boundary, which a sample of past designs does
not. On the welded beam variants the seeded population is better, because it is
feasible from the start where the walked one is not. The interview keeps what
its rules can express, and loses what they cannot. With a history drawn
uniformly, the explored ranges cover the whole box on eleven of the twelve
problems, so the fading outside them, the vocabulary, and the control question
are not exercised by the simulation.  The problems have three to seven variables
and two to five objectives, and IGD depends on how densely the reference front
is sampled, which hypervolume and epsilon do not. The interview is generic; the
welded beam variants show what a problem-specific one would add, questions about
the constraints that tie variables together, and how much that helps is a matter
for further studies.

\section{Conclusions}
\label{sec:conclusions}

An engineer's knowledge of how a problem behaves, asked for in words and without
any preference, is enough to build a belief rule base to walk an initial
population to warm start EMO methods without evaluating the problem. On twelve
engineering problems with three EMO methods, the warm start was significantly
better than a cold start on six to ten problems at the larger population size
and worse on one or two, gave the method a head start of three to four
generations, and the same interview answered at random was never better than the
cold start in aggregate.  The same rule base reads the final population back to
the engineer, showing which stated effects the good designs bear out and what
the front adds that the engineer might have never said. The gain is a head start
under a small budget rather than a better front in the long run. What we propose
is one way of beginning to bring expert knowledge into EMO with a generic
interview; adapting it to a problem, and validating it with real people, are the
next steps.

\begin{credits}
    \subsubsection{\ackname}
    This work was supported by the Research Council of Finland
    (grant number 355346) and is part of the thematic research area Decision
    Analytics Utilizing Causal Models and Multiobjective Optimization (DEMO,
    \url{https://www.jyu.fi/demo}) at the University of Jyväskylä.
\end{credits}

\bibliographystyle{splncs04}
\phantomsection\addcontentsline{toc}{section}{References}
\bibliography{references}
\clearpage


\section*{Supplementary material}

# Supplementary Material for “Ask Before You Guess: Using Belief Rule Bases of Expert Knowledge to Warm Start EMO”


Giovanni Misitano
Faculty of Information Technology, University of Jyväskylä,
P.O. Box 35 (Agora), 40014, University of Jyväskylä, Finland
giovanni.a.misitano@jyu.fi



**Abstract**

This document supplements the paper “Ask Before You Guess” [10], in which an engineer’s knowledge of how a problem behaves is elicited in a semi-structured interview, turned into a belief rule base, and used to walk the initial population of an evolutionary multiobjective optimization (EMO) method to where the rule base expects feasible and good designs, without evaluating the problem. It can be read on its own. Sections 2–4 explain the method in more detail than the paper has room for: how the answers become a rule base and how the rule base reads a design, how the walk proceeds, and every setting the method and the experiments use, with how it was chosen. Sections 5–9 give the simulated engineer, the problems, the complete results, a check on the simulation, and the worked example of the welded T-beam in full. Every table and figure here is produced by the released workflow [8] from the same stored results as the paper.


**A note on versions.** This document accompanies the final version of the paper, which differs from the version archived on arXiv in two respects that concern the numbers. It measures convergence with $IGD^+$ [4], which is weakly Pareto compliant, instead of IGD, and it counts the head start as the number of generations the cold start needs, after its first, to reach the warm arm’s first value, whereas the archived version counts the generation at which the cold start reaches that value, one more. All numbers come from the same runs; Table 9 gives the head start on IGD as well. All changes to the archived version are listed in the comments of its arXiv record.

## 1 The Idea in Brief

An EMO method usually starts from a random population and spends its first generations finding where the feasible and good designs are. An engineer who has worked with a problem often knows much of this already: which way each variable pushes each output, which designs fail, and what to change first when they do. The method proposed in the paper has three steps.

1. **Ask.** A short interview (Table 1) asks the engineer how the problem behaved in past designs, not which designs or trade-offs they would prefer. The answers are words: low, typical, or high for a variable; low, middling, or high for an output; always, usually, or sometimes for how often an effect holds.

2. **Represent.** The answers become a belief rule base, a set of if-then rules whose conclusions are beliefs over the bands of each output. A word like *usually* becomes a belief of 0.7, and the remaining 0.3 is left unassigned: it is the engineer’s ignorance, and it is kept as such.

3. **Walk.** Each member of the initial population starts at a random design and is moved, step by step, in the directions the rule base gives: first away from failure, then toward better values of the objectives, until it reaches the point where the rule base expects failure to begin. No evaluation of the problem is spent. The walked population is handed to an unchanged EMO method.

After the run, the same rule base reads the final population back to the engineer (Section 9.1).

Table 1: The interview. Every question is about past attempts; the control question at the end removes any answer that depends on what the engineer wants.

| Question | What the rule base takes from it |
| --- | --- |
| **Vocabulary.** For each variable, what would you call low, typical and high? | The three levels of each variable, at the bottom, middle and top of its range |
| **Explored ranges.** Which ranges of each variable have you actually tried? | Where the rules hold with full belief; outside, belief fades to ignorance |
| **Attempts.** How many designs have you evaluated, and how many of them failed? | The ballpark for failure, from the share that failed |
| **Single effects.** If you raise a variable a little, which outputs move, and which way? Does that hold always, usually or sometimes? | One rule per variable and level; the band from the ballpark and the direction, the mass from the word: 1.0, 0.7 or 0.4 |
| **Ballpark.** Of everything you evaluated, where did each output mostly land: low, middling or high? | The band the three levels of a variable are placed around, in the stated direction |
| **Repair.** When a design fails, what do you change first? And second? | Trust on the failure output, discounted down the order and never below the mass of sometimes |
| **Surprises.** Which combinations of two settings behaved differently from what the single effects would suggest? Which combinations failed, or cannot be built or run, whatever they cost? | One two-condition rule each, naming only the surprising outputs, with twice the weight of a one-condition rule |
| **Control.** Would any of your answers change if the client/decision maker/stakeholder cared more about one output than another? | Any answer that would change is a preference and is dropped |

# 2 The Belief Rule Base

## 2.1 From Answers to Rules

A belief rule has the form

$$\text{if } x_i \text{ is } A_i \text{ [and } x_j \text{ is } A_j\text{], then } \{(\text{low}, \beta_1), (\text{middling}, \beta_2), (\text{high}, \beta_3)\}, \tag{1}$$

with one such belief distribution for each output the rule speaks about, where $A_i$ is a level of the variable $x_i$ (low, typical, or high), and the beliefs satisfy $\beta_1 + \beta_2 + \beta_3 \leq 1$. Whatever is missing from one is unassigned belief, that is, ignorance. Failure is treated as one more output, with the same three bands, from low (expected to pass) to high (expected to fail). The levels of every variable sit at the bottom, middle, and top of its range; the bands of an output are the thirds of the values the engineer has seen.

The rules are built from the answers as follows.

- **One rule per variable and level.** For each variable and each of its three levels, one rule collects every single effect the engineer stated for that variable. The ballpark answer places the band at the typical level, and the stated direction moves the low and high levels one band down or up. The belief on that band is the frequency word: 1.0 for *always*, 0.7 for *usually*, 0.4 for *sometimes*. A variable the engineer said nothing about gives no rule.

- **The repair order** lowers the belief on failure of each variable after the first named by a fixed factor per rank, never below the belief of *sometimes*.

- **Each surprise** becomes one rule with two conditions that speaks only about the outputs that surprised, with a belief of 1.0 when the engineer saw the combination ten times or more and 0.7 otherwise. It weighs twice a one-condition rule, being the more specific statement.

- **The control question** removes every answer that would change if a stakeholder cared more about one output than another, so that no rule carries a preference.

Tables 14 and 15 in Section 9 show a complete interview and the 17 rules it became.

## 2.2 How the Rule Base Reads a Design

To read a design, the rule base proceeds in four steps, following the evidential reasoning approach of belief rule bases [13] in the analytic form of Wang et al. [12] as implemented in `desdeo-brb` [9].

1. **Match.** Each variable's value belongs to each of its three levels to a degree: a Gaussian centred at the level, normalized so that the three degrees sum to one. A value halfway between two levels belongs to both equally.

2. **Activate.** A rule is activated by the product of the degrees of its conditions, times its weight; the activations are normalized to sum to one over all rules.

3. **Combine.** The beliefs of the activated rules are combined, per output, with the evidential reasoning algorithm into one belief over the three bands. Rules that agree reinforce each other, rules that disagree weaken each other, and unassigned belief stays unassigned: ignorance in the rules becomes ignorance in the conclusion. Outside the ranges the engineer has explored, the combined belief is further faded toward ignorance.

4. **Summarize.** For every output, the combined belief gives two numbers: the *expected position*, the belief-weighted average of the band positions 0 (low), 0.5 (middling), and 1 (high), and the *ignorance*, the belief left unassigned. A design whose expected position on failure exceeds 0.5 is *expected to fail*.

**A worked example.** Take the engineer of the welded T-beam in Section 9, and a design with a high weld height, a typical weld length, a low beam height, and a typical beam thickness. Table 2 lists the rules the design activates most. Two surprises lead, both saying that a low beam height in these combinations fails, followed by the single-effect rules of the high weld height and the low beam height, which agree on failure. Table 3 shows what they conclude together: most of the belief on failure sits on the high band, so the expected failure position is high and the design is expected to fail. The cost, on which the activated rules disagree and speak with little belief, is left mostly unassigned. The walk of Section 3 uses exactly these two numbers per output, and nothing else from the rule base.

Table 2: How the rule base of welded beam, T-beam, seed 1, reads one design: weld height 226 mm (high), weld length 155 mm (typical), beam height 34 mm (low), beam thickness 128 mm (typical). The rules it activates most, with their normalized activation.

| Activation | If | Then (belief) |
| ---: | --- | --- |
| 0.15 | weld height is high and beam height is low | deflection low (0.7), failure high (0.7) |
| 0.14 | beam height is low and beam thickness is typical | deflection low (0.7), failure high (0.7) |
| 0.11 | weld height is high | cost high (1.0), deflection low (0.4), failure high (0.7) |
| 0.11 | beam height is low | cost low (0.4), deflection high (0.4), failure high (0.6) |
| 0.10 | weld length is typical | deflection middling (0.4) |
| 0.10 | beam thickness is typical | cost middling (0.7), deflection middling (1.0) |
| 0.05 | beam height is typical | cost middling (0.4), deflection middling (0.4), failure middling (0.6) |
| 0.05 | weld height is typical | cost middling (1.0), deflection middling (0.4), failure middling (0.7) |
| 0.04 | weld length is low and beam height is low | failure high (0.7) |
| 0.04 | weld height is high and weld length is low | failure high (0.7) |
| 0.12 | *the other rules together* | |

Table 3: The combined belief of the activated rules for the same design, per output, and the expected band position (0 low, 0.5 middling, 1 high) the walk reads. The expected failure position 0.92 is above the threshold 0.5, so the design is expected to fail.

| Output | low | middling | high | ignorance | position |
| --- | ---: | ---: | ---: | ---: | ---: |
| cost | 0.08 | 0.18 | 0.16 | 0.59 | 0.61 |
| deflection | 0.34 | 0.20 | 0.08 | 0.38 | 0.30 |
| failure | 0.02 | 0.06 | 0.50 | 0.42 | 0.92 |

# 3 The Walk

The rule base is used neither as a surrogate to be optimized nor as a filter to reject random designs. It gives directions to walk in.

**Directions.** At the point where a walk stands, each variable is moved a little up and a little down, by a fixed share of its range, and the change in the expected position of each output is recorded. This gives, for every variable and output, a *sign*, which way the output moves when the variable is raised, and a *pull*, the variable's share of the total movement of that output. Directions are read afresh wherever a walk sets out from, so a rule about one corner of the search space steers the walks that pass through that corner.

**Weightings.** The members of the population are spread over the trade-offs between the objectives by giving each member one weighting of the objectives, taken from the simplex lattice of Das and Dennis [1] at the finest resolution that holds the population and thinned evenly, keeping every corner. The walk thus prefers no trade-off.

**Steps.** Algorithm 1 gives the walk of one member. In words: draw a random design; if the rule base expects it to fail, move away from failure until the first design expected to pass, the *seat*; from the seat, slide along the member's weighted direction of improvement for as long as the rule base still expects the design to pass, and keep the last such design. Each line is examined at a fixed number of evenly spaced points. A member whose walk finds no seat is redrawn, up to a fixed number of times; if the population cannot be filled, the members found are repeated, and if no member finds a seat at all, the arm falls back to the cold start's random population and records that it did so (Table 11).

**Algorithm 1** The walk of one member, with its weighting $w$ of the objectives. All tests are the rule base's predictions; the problem is not evaluated.

```
for up to 12 attempts do
    x ← a design drawn uniformly at random
    if x is expected to fail then
        d ← − sign × pull on failure, read at x
        x ← the first design on the line from x along d expected to pass
        if there is none then continue
        end if
    end if
    d ← − ∑_j w_j sign_j × pull_j over the objectives j, read at x, normalized
    return the last design on the line from x along d before the first one expected to fail
end for
return nothing (the member is not found)
```

**What the walk does.** Figure 1 shows one repetition's walk on two problems, in the objective space, where the walk itself never looks. On the four-bar truss, which has no constraints, the random starts are spread over the objective space, and the walked members lie along the reference front, spread over its whole length. On the constrained car side problem, the walk also moves designs across the boundary of the feasible region: in this repetition, 31% of the walked members are feasible against 20% of the random starts they were walked from. The walk is only as good as the rule base: where the rules miss how constraints tie variables together, as on some of the welded beam variants, the walked members are no more feasible than random ones, which the paper discusses.

# 4 Settings and How They Were Chosen

Table 4 lists every setting of the method, of the simulated engineer, and of the experiments. All were fixed before the experiments, chosen as plausible round values, and none was tuned per problem or adjusted after seeing results; how sensitive the results are to them has not been studied. The settings of the method would carry over to a real engineer; those of the simulated engineer exist only because the engineer is simulated.

**The budget and the population sizes.** The method is meant for problems whose evaluations are expensive, where only a few generations can be afforded and where a better start matters most. The budget of 1050 evaluations is ten generations at the larger population size. The population sizes are resolved to the sizes the reference-vector lattice of NSGA-III realizes, so that the three optimizers run with the same populations: 105 stays 105 on two and three objectives and becomes 126 on five, and 42 stays 42 on two objectives and becomes 45 on three and 35 on five. The smaller population spends the same budget on more generations, which shows how the head start fares when there are more generations to catch up in.

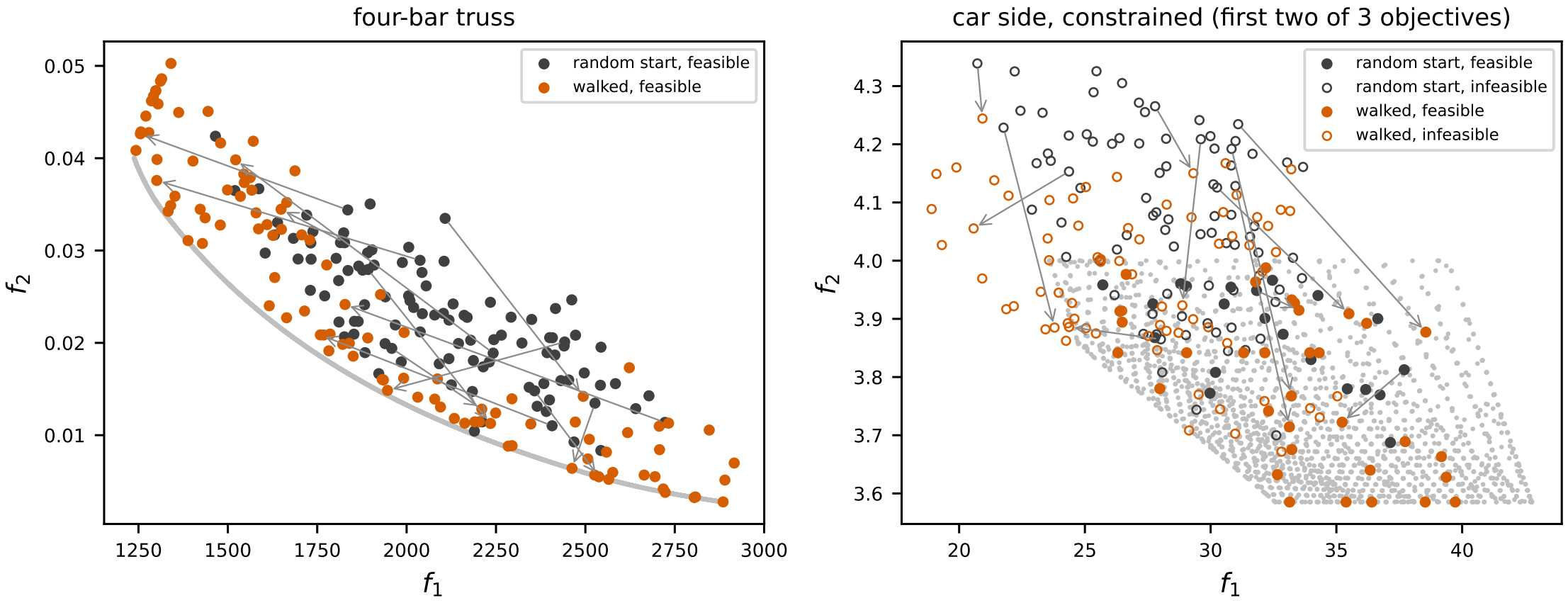


Figure 1: The walk in the objective space, for the interview arm, seed 1, with a population of 105: each random start (grey) and the design it was walked to (orange), filled when feasible and hollow when not, with an arrow from start to walked design for twelve members spread over the population. The light grey points are the reference front. The walk reads only the rule base; the objectives are evaluated here for the figure alone.

Table 4: Every setting of the method, of the simulated engineer, and of the experiment. All were fixed before the experiments and not tuned per problem.

| Setting | Value | What it does |
|---|---|---|
| *Method (would apply with a real engineer)* | | |
| Belief of *always*, *usually*, *sometimes* | 1.0, 0.7, 0.4 | mass on the band named; the rest is ignorance |
| Levels *low*, *typical*, *high* | 0, 0.5, 1 | positions on each variable's range |
| Membership width | 0.6 of the level spacing | how far a level's rules reach (Gaussian, normalized) |
| Repair discount | 0.85 per rank | belief on failure of each later variable in the repair order |
| Belief of a surprise | 1.0 if seen 10 times or more, else 0.7 | mass of a two-condition rule |
| Weight of a surprise | 2.0 | against a one-condition rule |
| Fading outside explored ranges | width 0.15 of the range | belief fades to ignorance where the engineer has not been |
| Failure threshold | 0.5 | expected failure position above which a design is expected to fail |
| Surprises asked for | 5 | at most this many two-condition rules |
| Local reading | 0.15 of the range | half-width of the step used to read directions |
| Points per line | 120 | resolution of each slide across the search space |
| Starts per member | up to 12 | random starts tried before a member is given up |
| Weightings | lattice | Das–Dennis lattice, thinned evenly, corners kept |
| *Simulated engineer (this study only)* | | |
| History | 100 designs | uniform draws kept while feasible, better half by one random weighting |
| Raw attempts | 30% of the history | drawn whether or not feasible, so that failure has a direction |
| Effect claimed | $\lvert\rho\rvert \geq 0.15$ | Spearman rank correlation over the history |
| Frequency words | *always* from 0.6, *usually* from 0.35 | *sometimes* below |
| Surprise support | 6 attempts, 70% in one band | or 90% failed |
| *Experiment* | | |
| Budget | 1050 evaluations | per run |
| Population sizes | 105, 42 | resolved to the reference-vector lattice |
| Repetitions | 20 seeds | shared by the arms |
| Hypervolume reference point | 1.1 | per normalized objective |
| Significance level | 0.05 | paired Wilcoxon signed-rank test |

**The optimizers.** NSGA-II [2], NSGA-III [3], and IBEA [14] select by different principles, namely dominance with crowding, reference directions, and an indicator, so that a head start is not tied to one of them. They are used as implemented in DESDEO [7], with their default settings: simulated binary crossover and bounded polynomial mutation, both with a distribution index of 20 (30 for the crossover of NSGA-III), a crossover probability of 0.9 per pair for NSGA-II and 1.0 otherwise, and for IBEA the additive epsilon indicator with a scaling factor of 0.05.

**Constraints.** NSGA-II uses constrained domination [2]: a feasible solution dominates an infeasible one, and of two infeasible solutions the one with the smaller total violation dominates. NSGA-III and IBEA select feasible solutions first and, among infeasible ones, those with the smaller total violation. The total violation is the sum of the positive parts of the constraint values.

**Indicators and missing values.** In every generation, only the feasible members of the population are measured, against the reference front, after normalizing the objectives by the ideal and nadir points of the front. A population with no feasible member has a hypervolume of zero and no $IGD^+$ or epsilon value. In the paired tests, a seed whose final value is missing in either arm is left out of the pair; this happened in 20 of the 4320 runs, all of the bluffing arm (marked as missing in Table 10).

# 5 The Simulated Engineer

The engineer of the experiments is simulated from a design history. The history stands for the engineer's experience: 100 designs, as many as the T-beam engineer of the paper's example has built, drawn uniformly from the search space and kept while feasible, ranked by one random weighting of the objectives with the better half retained, and with 30% of the history replaced by raw attempts drawn whether or not they are feasible, so that failure has a direction the engineer can report. Producing a history costs about 170 objective evaluations per repetition, outside the optimizer's budget; a real engineer's experience is already paid for.

The answers are read off the history. An effect is claimed when the Spearman rank correlation of the variable and the output over the history is at least 0.15 in absolute value, and it holds *always* from 0.6, *usually* from 0.35, and *sometimes* below. The bands are the thirds of each output's values over the history, the explored ranges are the history's ranges, the repair order ranks the variables by their correlation with failure, and a surprise is a combination of two variables at one level each that was attempted at least six times, mostly landing in one band that differs from what the single effects suggest by a full band, or mostly failing.

**The bluffer.** As a control, a second engineer answers the same interview at random. The bluffer makes as many claims as the honest engineer and in the same places, but the direction of each effect, its frequency word, the ballpark band, the bands of every surprise, and the repair order are drawn by chance. The counts and the explored ranges are kept. Comparing the two separates the content of the knowledge from its form.

**A caveat.** A rank correlation over a selected history can show an effect that only the selection induces. With two independent variables that each set one of two objectives, keeping the better half under equal weights and mixing in 30% raw attempts correlates one variable with the other objective at about $-0.23$, above the threshold of 0.15, although raising that variable leaves that objective unchanged. A real engineer would instead report what changing one variable does.

# 6 Problems and Reference Fronts

Table 5 lists the twelve problems. Every indicator is computed against a reference front approximated once per problem by pooling the feasible non-dominated final solutions of NSGA-III, RVEA, and NSGA-II, each run with a population of about 1000, resolved to the lattice, for 2000 generations and three seeds.

Table 5: The problems, with their numbers of variables ($n$), objectives ($k$), and constraints, and their reference fronts: the number of points, how they were approximated (pooled feasible non-dominated final solutions, resolved to the lattice), and their hypervolume under the reference point of the paper, which is the largest value a run can attain.

| Problem | $n$ | $k$ | Constr. | Front | Front made with | Front HV |
| --- | --- | --- | --- | --- | --- | --- |
| rocket injector | 4 | 3 | 0 | 2795 | NSGA-III, RVEA, NSGA-II; population 990, 2000 generations, seeds 1, 2, 3 | 0.907 |
| crashworthiness | 5 | 3 | 0 | 2745 | NSGA-III, RVEA, NSGA-II; population 990, 2000 generations, seeds 1, 2, 3 | 1.048 |
| car side | 7 | 3 | 0 | 2261 | NSGA-III, RVEA, NSGA-II; population 990, 2000 generations, seeds 1, 2, 3 | 0.859 |
| car side, constrained | 7 | 3 | 10 | 2694 | NSGA-III, RVEA, NSGA-II; population 990, 2000 generations, seeds 1, 2, 3 | 0.859 |
| four-bar truss | 4 | 2 | 0 | 4090 | NSGA-III, RVEA, NSGA-II; population 1000, 2000 generations, seeds 1, 2, 3 | 0.889 |
| welded beam, solid | 4 | 2 | 4 | 3638 | NSGA-III, RVEA, NSGA-II; population 1000, 2000 generations, seeds 1, 2, 3 | 1.156 |
| welded beam, hollow | 5 | 2 | 6 | 3399 | NSGA-III, RVEA, NSGA-II; population 1000, 2000 generations, seeds 1, 2, 3 | 1.164 |
| welded beam, T-beam | 4 | 2 | 5 | 3508 | NSGA-III, RVEA, NSGA-II; population 1000, 2000 generations, seeds 1, 2, 3 | 1.080 |
| welded beam, channel | 6 | 2 | 6 | 3660 | NSGA-III, RVEA, NSGA-II; population 1000, 2000 generations, seeds 1, 2, 3 | 1.116 |
| welded beam, tapered | 7 | 2 | 7 | 3467 | NSGA-III, RVEA, NSGA-II; population 1000, 2000 generations, seeds 1, 2, 3 | 1.134 |
| welded beam, Ragsdell | 4 | 2 | 4 | 3808 | NSGA-III, RVEA, NSGA-II; population 1000, 2000 generations, seeds 1, 2, 3 | 1.121 |
| water resources | 3 | 5 | 7 | 5423 | NSGA-III, RVEA, NSGA-II; population 1001, 2000 generations, seeds 1, 2, 3 | 0.938 |

# 7 Complete Results

**Wins and losses.** Table 6 counts the problems on which one arm is significantly better or worse than another, for every optimizer, population size, and pair of arms, and Tables 7 and 8 give the outcome on every problem. A difference is significant when a paired Wilcoxon signed-rank test over the twenty seeds on the final value gives $p < 0.05$; the per-problem tests are not corrected for the number of problems, and the counts summarize the per-problem outcomes rather than forming a single test.

Table 6: Wins/losses over the twelve problems for every optimizer, population size, and pair of arms (paired Wilcoxon signed-rank test over twenty seeds on the final value, $p < 0.05$), with the median head start in generations and the share of seeds in which the cold start caught up, both on $\mathrm{IGD}^+$. The paper reports the rows of the interview against the cold start and against the bluffer.

| Optimizer | Pop. | Comparison | $\mathrm{IGD}^+$ | HV | $\epsilon$ | Head start | Caught up |
| --- | --- | --- | --- | --- | --- | --- | --- |
| IBEA | 105 | interview vs cold | 9/1 | 8/1 | 8/1 | 3.5 | 31% |
| IBEA | 105 | bluffer vs cold | 1/5 | 3/6 | 0/5 | 0.0 | 74% |
| IBEA | 105 | interview vs bluffer | 11/0 | 11/0 | 10/0 | 3.5 | 31% |
| IBEA | 42 | interview vs cold | 5/1 | 6/1 | 3/1 | 3.5 | 47% |
| IBEA | 42 | bluffer vs cold | 1/5 | 1/4 | 0/4 | 0.0 | 84% |
| IBEA | 42 | interview vs bluffer | 9/0 | 9/0 | 8/0 | 3.5 | 47% |
| NSGA-II | 105 | interview vs cold | 9/1 | 8/1 | 8/1 | 3.5 | 30% |
| NSGA-II | 105 | bluffer vs cold | 1/6 | 3/7 | 2/7 | 0.0 | 75% |
| NSGA-II | 105 | interview vs bluffer | 11/0 | 11/0 | 10/0 | 3.5 | 30% |
| NSGA-II | 42 | interview vs cold | 8/1 | 7/1 | 5/1 | 4.0 | 55% |
| NSGA-II | 42 | bluffer vs cold | 1/5 | 0/4 | 0/3 | 0.0 | 86% |
| NSGA-II | 42 | interview vs bluffer | 7/0 | 8/0 | 6/0 | 4.0 | 55% |
| NSGA-III | 105 | interview vs cold | 10/0 | 10/0 | 8/1 | 4.0 | 31% |
| NSGA-III | 105 | bluffer vs cold | 0/4 | 2/5 | 1/3 | 0.0 | 72% |
| NSGA-III | 105 | interview vs bluffer | 11/0 | 11/0 | 10/0 | 4.0 | 31% |
| NSGA-III | 42 | interview vs cold | 7/1 | 7/1 | 6/1 | 3.5 | 45% |
| NSGA-III | 42 | bluffer vs cold | 0/6 | 0/5 | 0/5 | 0.0 | 83% |
| NSGA-III | 42 | interview vs bluffer | 10/0 | 9/0 | 7/0 | 3.5 | 45% |

**Head start and catch-up.** Table 9 gives the head start of the interview arm over the cold start and the share of seeds in which the cold start caught up, read on each indicator. The head start is a lower bound: it is taken over the seeds on which the cold start reaches the warm arm's first value within the budget.

Table 7: Per-problem outcomes at population size 105: for each optimizer and pair of arms (I interview, C cold, B bluffer), one mark per indicator, in the order $IGD^+$, HV, $\epsilon$: + significantly better, − significantly worse, · no significant difference.

| | NSGA-III | | | NSGA-II | | | IBEA | | |
|---|---|---|---|---|---|---|---|---|---|
| Problem | I/C | B/C | I/B | I/C | B/C | I/B | I/C | B/C | I/B |
| car side | +++ | ··· | +++ | +++ | ··· | +++ | +++ | ··· | +++ |
| car side, constrained | +++ | ··· | +++ | +++ | −−− | +++ | +++ | ··− | +++ |
| crashworthiness | +++ | ·+· | +++ | +++ | ·+· | +++ | +++ | ·+· | +++ |
| four-bar truss | +++ | ··· | +++ | +++ | ··· | +++ | +++ | ··− | +++ |
| welded beam, channel | ++· | ··· | +++ | ++· | −−− | +++ | ··· | −−· | +++ |
| welded beam, hollow | ··− | −−− | ··· | −−− | −−− | ··· | −−− | −−· | ··· |
| welded beam, Ragsdell | +++ | −−· | +++ | ··· | −−− | +++ | +++ | −−− | +++ |
| welded beam, solid | +++ | −−− | +++ | +·+ | −−− | +++ | +·· | −−− | +++ |
| welded beam, tapered | +++ | ·−· | +++ | +++ | ·−− | +++ | +++ | ·−· | +++ |
| welded beam, T-beam | ··· | −−− | +++ | ··· | −−− | +++ | ··· | −−− | ++· |
| rocket injector | +++ | ·++ | +++ | +++ | ·++ | ++· | +++ | ·+· | +++ |
| water resources | ++· | ··· | ++· | +++ | +++ | +++ | +++ | ++· | +++ |

Table 8: Per-problem outcomes at population size 42: for each optimizer and pair of arms (I interview, C cold, B bluffer), one mark per indicator, in the order $IGD^+$, HV, $\epsilon$: + significantly better, − significantly worse, · no significant difference.

| | NSGA-III | | | NSGA-II | | | IBEA | | |
|---|---|---|---|---|---|---|---|---|---|
| Problem | I/C | B/C | I/B | I/C | B/C | I/B | I/C | B/C | I/B |
| car side | +++ | ··· | ++· | ++· | ··· | +++ | +++ | ++· | +++ |
| car side, constrained | +++ | ··− | +++ | +++ | −−− | +++ | ++· | −−− | +++ |
| crashworthiness | ++· | ··· | ++· | ++· | ··· | +++ | ·+· | ··· | ++· |
| four-bar truss | +++ | −·− | +++ | +++ | −·· | +++ | +++ | ··· | +++ |
| welded beam, channel | ··· | −−− | +·· | ··· | −−− | ++· | ··· | −−− | ++· |
| welded beam, hollow | −−− | −−· | ··· | −−− | −−− | ··· | −−− | −−− | ··· |
| welded beam, Ragsdell | +++ | −−· | +++ | +++ | ··· | +++ | ··· | ··· | +++ |
| welded beam, solid | ··· | ··· | +++ | +·· | ··· | ··· | +++ | ··· | +++ |
| welded beam, tapered | +++ | −−− | +++ | ··· | ·−· | +++ | ··· | −−− | +++ |
| welded beam, T-beam | ··· | −−− | +++ | ··· | −·· | ··· | ··· | −·· | ··· |
| rocket injector | +++ | ··· | +++ | +++ | ··· | ·+· | ++· | ··· | +++ |
| water resources | ··· | ··· | ··· | +++ | +·· | ··· | ··· | ··· | ··+ |

Table 9: Head start and catch-up of the interview arm over the cold start, read on each indicator. Head start: median over problems of the median number of generations the cold start needs, after its first, to reach the value the interview arm has in its first generation. Caught up: share of seeds in which the cold start is no worse than the interview arm within the budget. The final version of the paper reports $IGD^+$, the version archived on arXiv IGD.

| | Head start (generations) | | | | Cold start caught up | | | |
|---|---|---|---|---|---|---|---|---|
| Optimizer, pop. | $IGD^+$ | IGD | HV | $\epsilon$ | $IGD^+$ | IGD | HV | $\epsilon$ |
| IBEA, 105 | 3.5 | 2.2 | 2.2 | 2.8 | 31% | 51% | 32% | 45% |
| IBEA, 42 | 3.5 | 2.8 | 3.0 | 2.8 | 47% | 60% | 47% | 61% |
| NSGA-II, 105 | 3.5 | 2.0 | 3.5 | 3.5 | 30% | 42% | 31% | 44% |
| NSGA-II, 42 | 4.0 | 3.5 | 3.0 | 3.5 | 55% | 64% | 48% | 71% |
| NSGA-III, 105 | 4.0 | 3.5 | 2.8 | 2.5 | 31% | 42% | 34% | 43% |
| NSGA-III, 42 | 3.5 | 3.0 | 4.0 | 2.8 | 45% | 53% | 46% | 64% |

**Trajectories.** Figures 2–7 show, for every optimizer and population size, the median and interquartile band over seeds of every indicator per generation, and the set coverage of each warm arm against the cold start.

**Final values.** Table 10 gives the final $IGD^+$ of every arm on every problem and configuration, which shows the repetitions on which a warm arm stalled. On the hollow variant of the welded beam, the interview arm starts slightly better than the cold start but ends worse with every optimizer: the binding constraints relate the wall thickness to the beam's height and width, which a one-condition rule cannot express.

Table 10: Final $IGD^+$ per configuration, problem, and arm: median over seeds and, in brackets, the interquartile range. “Missing” counts the seeds whose final population had no feasible member, which have no $IGD^+$ and are left out of the median and the range.

| Optimizer, pop. | Problem | cold | interview | bluffer |
| --- | --- | --- | --- | --- |
| IBEA, 105 | car side | 0.054 (0.050–0.056) | 0.032 (0.030–0.034) | 0.044 (0.040–0.052) |
| IBEA, 105 | car side, constrained | 0.073 (0.070–0.076) | 0.036 (0.034–0.040) | 0.076 (0.054–0.201) |
| IBEA, 105 | crashworthiness | 0.031 (0.030–0.033) | 0.015 (0.015–0.017) | 0.024 (0.018–0.034) |
| IBEA, 105 | four-bar truss | 0.010 (0.009–0.011) | 0.005 (0.005–0.005) | 0.011 (0.008–0.016) |
| IBEA, 105 | welded beam, channel | 0.072 (0.058–0.076) | 0.045 (0.033–0.064) | 0.099 (0.057–0.198) |
| IBEA, 105 | welded beam, hollow | 0.044 (0.032–0.062) | 0.062 (0.047–0.083) | 0.060 (0.040–0.111), 2 missing |
| IBEA, 105 | welded beam, Ragsdell | 0.037 (0.025–0.049) | 0.016 (0.014–0.022) | 0.063 (0.039–0.207) |
| IBEA, 105 | welded beam, solid | 0.020 (0.018–0.033) | 0.011 (0.008–0.015) | 0.036 (0.021–0.142) |
| IBEA, 105 | welded beam, tapered | 0.287 (0.187–0.387) | 0.173 (0.118–0.230) | 0.423 (0.206–0.751), 2 missing |
| IBEA, 105 | welded beam, T-beam | 0.038 (0.030–0.055) | 0.042 (0.027–0.078) | 0.098 (0.048–0.227) |
| IBEA, 105 | rocket injector | 0.024 (0.023–0.026) | 0.018 (0.018–0.018) | 0.022 (0.020–0.026) |
| IBEA, 105 | water resources | 0.030 (0.030–0.031) | 0.027 (0.027–0.028) | 0.029 (0.028–0.030) |
| IBEA, 42 | car side | 0.050 (0.047–0.053) | 0.039 (0.038–0.041) | 0.046 (0.042–0.051) |
| IBEA, 42 | car side, constrained | 0.059 (0.051–0.066) | 0.043 (0.041–0.044) | 0.082 (0.056–0.139) |
| IBEA, 42 | crashworthiness | 0.021 (0.020–0.028) | 0.018 (0.017–0.019) | 0.022 (0.018–0.046) |
| IBEA, 42 | four-bar truss | 0.010 (0.009–0.012) | 0.007 (0.007–0.007) | 0.012 (0.009–0.013) |
| IBEA, 42 | welded beam, channel | 0.026 (0.020–0.047) | 0.033 (0.025–0.048) | 0.052 (0.042–0.127) |
| IBEA, 42 | welded beam, hollow | 0.033 (0.026–0.045) | 0.076 (0.041–0.102) | 0.049 (0.029–0.131) |
| IBEA, 42 | welded beam, Ragsdell | 0.017 (0.016–0.034) | 0.015 (0.010–0.022) | 0.035 (0.024–0.117) |
| IBEA, 42 | welded beam, solid | 0.013 (0.008–0.027) | 0.007 (0.006–0.009) | 0.021 (0.009–0.046) |
| IBEA, 42 | welded beam, tapered | 0.180 (0.086–0.270) | 0.115 (0.045–0.173) | 0.307 (0.179–0.621), 2 missing |
| IBEA, 42 | welded beam, T-beam | 0.020 (0.016–0.046) | 0.022 (0.013–0.060) | 0.044 (0.021–0.128) |
| IBEA, 42 | rocket injector | 0.026 (0.025–0.026) | 0.025 (0.025–0.025) | 0.026 (0.025–0.027) |
| IBEA, 42 | water resources | 0.055 (0.054–0.060) | 0.054 (0.052–0.058) | 0.054 (0.053–0.057) |
| NSGA-II, 105 | car side | 0.077 (0.070–0.083) | 0.052 (0.048–0.055) | 0.066 (0.060–0.078) |
| NSGA-II, 105 | car side, constrained | 0.096 (0.092–0.099) | 0.056 (0.052–0.061) | 0.119 (0.091–0.228) |
| NSGA-II, 105 | crashworthiness | 0.037 (0.033–0.040) | 0.018 (0.017–0.020) | 0.030 (0.022–0.038) |
| NSGA-II, 105 | four-bar truss | 0.012 (0.011–0.012) | 0.006 (0.005–0.006) | 0.012 (0.010–0.016) |
| NSGA-II, 105 | welded beam, channel | 0.062 (0.047–0.072) | 0.043 (0.035–0.048) | 0.072 (0.064–0.179) |
| NSGA-II, 105 | welded beam, hollow | 0.042 (0.035–0.054) | 0.065 (0.052–0.090) | 0.065 (0.050–0.115), 2 missing |
| NSGA-II, 105 | welded beam, Ragsdell | 0.037 (0.034–0.046) | 0.023 (0.019–0.032) | 0.074 (0.049–0.271) |
| NSGA-II, 105 | welded beam, solid | 0.020 (0.014–0.035) | 0.012 (0.010–0.017) | 0.042 (0.023–0.144) |
| NSGA-II, 105 | welded beam, tapered | 0.286 (0.232–0.394) | 0.182 (0.121–0.211) | 0.445 (0.229–0.797), 2 missing |
| NSGA-II, 105 | welded beam, T-beam | 0.044 (0.032–0.064) | 0.062 (0.036–0.080) | 0.127 (0.048–0.256) |
| NSGA-II, 105 | rocket injector | 0.040 (0.036–0.042) | 0.030 (0.029–0.031) | 0.035 (0.031–0.040) |
| NSGA-II, 105 | water resources | 0.071 (0.067–0.076) | 0.045 (0.043–0.047) | 0.052 (0.048–0.059) |
| NSGA-II, 42 | car side | 0.077 (0.075–0.084) | 0.073 (0.069–0.075) | 0.080 (0.073–0.088) |
| NSGA-II, 42 | car side, constrained | 0.098 (0.095–0.108) | 0.075 (0.072–0.077) | 0.127 (0.098–0.176) |
| NSGA-II, 42 | crashworthiness | 0.032 (0.029–0.038) | 0.026 (0.023–0.033) | 0.033 (0.029–0.050) |
| NSGA-II, 42 | four-bar truss | 0.013 (0.012–0.015) | 0.012 (0.011–0.012) | 0.015 (0.013–0.017) |
| NSGA-II, 42 | welded beam, channel | 0.032 (0.026–0.048) | 0.030 (0.018–0.049) | 0.062 (0.034–0.096) |
| NSGA-II, 42 | welded beam, hollow | 0.046 (0.034–0.052) | 0.058 (0.050–0.092) | 0.070 (0.034–0.121) |
| NSGA-II, 42 | welded beam, Ragsdell | 0.022 (0.015–0.032) | 0.015 (0.012–0.017) | 0.031 (0.021–0.186) |
| NSGA-II, 42 | welded beam, solid | 0.013 (0.010–0.053) | 0.011 (0.008–0.017) | 0.023 (0.009–0.121) |
| NSGA-II, 42 | welded beam, tapered | 0.139 (0.108–0.283) | 0.124 (0.073–0.199) | 0.265 (0.144–0.533), 2 missing |
| NSGA-II, 42 | welded beam, T-beam | 0.031 (0.016–0.055) | 0.023 (0.017–0.102) | 0.060 (0.034–0.206) |
| NSGA-II, 42 | rocket injector | 0.056 (0.054–0.060) | 0.052 (0.049–0.054) | 0.056 (0.051–0.059) |
| NSGA-II, 42 | water resources | 0.124 (0.111–0.149) | 0.106 (0.100–0.111) | 0.107 (0.095–0.122) |
| NSGA-III, 105 | car side | 0.072 (0.069–0.074) | 0.044 (0.043–0.047) | 0.059 (0.051–0.077) |
| NSGA-III, 105 | car side, constrained | 0.104 (0.091–0.111) | 0.047 (0.044–0.051) | 0.113 (0.079–0.212), 1 missing |
| NSGA-III, 105 | crashworthiness | 0.046 (0.043–0.050) | 0.019 (0.018–0.021) | 0.034 (0.025–0.050) |
| NSGA-III, 105 | four-bar truss | 0.015 (0.013–0.016) | 0.006 (0.006–0.007) | 0.013 (0.011–0.025) |
| NSGA-III, 105 | welded beam, channel | 0.082 (0.072–0.089) | 0.064 (0.038–0.073) | 0.089 (0.067–0.151) |
| NSGA-III, 105 | welded beam, hollow | 0.062 (0.049–0.072) | 0.071 (0.058–0.085) | 0.074 (0.056–0.146), 2 missing |
| NSGA-III, 105 | welded beam, Ragsdell | 0.053 (0.044–0.073) | 0.028 (0.023–0.035) | 0.069 (0.050–0.204) |
| NSGA-III, 105 | welded beam, solid | 0.044 (0.033–0.050) | 0.015 (0.013–0.017) | 0.067 (0.042–0.122) |
| NSGA-III, 105 | welded beam, tapered | 0.389 (0.292–0.488) | 0.199 (0.159–0.287) | 0.465 (0.289–0.802), 2 missing |
| NSGA-III, 105 | welded beam, T-beam | 0.057 (0.051–0.075) | 0.044 (0.039–0.097) | 0.169 (0.092–0.219) |
| NSGA-III, 105 | rocket injector | 0.035 (0.034–0.038) | 0.024 (0.023–0.025) | 0.031 (0.028–0.038) |
| NSGA-III, 105 | water resources | 0.058 (0.055–0.060) | 0.047 (0.043–0.049) | 0.053 (0.049–0.058) |
| NSGA-III, 42 | car side | 0.071 (0.068–0.077) | 0.058 (0.057–0.061) | 0.069 (0.059–0.074) |
| NSGA-III, 42 | car side, constrained | 0.087 (0.078–0.095) | 0.061 (0.058–0.064) | 0.098 (0.076–0.163) |
| NSGA-III, 42 | crashworthiness | 0.036 (0.034–0.039) | 0.029 (0.027–0.035) | 0.034 (0.032–0.047) |
| NSGA-III, 42 | four-bar truss | 0.014 (0.013–0.016) | 0.009 (0.009–0.010) | 0.018 (0.012–0.023) |
| NSGA-III, 42 | welded beam, channel | 0.035 (0.029–0.046) | 0.033 (0.028–0.051) | 0.074 (0.037–0.167) |

| Optimizer, pop. | Problem | cold | interview | bluffer |
| --- | --- | --- | --- | --- |
| NSGA-III, 42 | welded beam, hollow | 0.055 (0.043–0.060) | 0.057 (0.054–0.079) | 0.062 (0.038–0.138), 1 missing |
| NSGA-III, 42 | welded beam, Ragsdell | 0.030 (0.022–0.047) | 0.017 (0.014–0.024) | 0.049 (0.021–0.179) |
| NSGA-III, 42 | welded beam, solid | 0.017 (0.011–0.026) | 0.009 (0.009–0.014) | 0.026 (0.013–0.106) |
| NSGA-III, 42 | welded beam, tapered | 0.231 (0.161–0.333) | 0.111 (0.086–0.222) | 0.287 (0.201–0.445), 2 missing |
| NSGA-III, 42 | welded beam, T-beam | 0.039 (0.023–0.062) | 0.028 (0.017–0.037) | 0.064 (0.042–0.160) |
| NSGA-III, 42 | rocket injector | 0.046 (0.043–0.050) | 0.042 (0.040–0.043) | 0.046 (0.044–0.050) |
| NSGA-III, 42 | water resources | 0.086 (0.082–0.091) | 0.087 (0.082–0.091) | 0.085 (0.083–0.097) |

**Fallbacks.** Table 11 counts the repetitions in which the rule base expected every point the walk looked at to fail, so that the arm started from the cold start's population. The honest engineer's rule base never did; the bluffer's did on constrained problems.

Table 11: Repetitions, out of twenty, in which the rule base expected every point the walk looked at to fail, so that the arm started from the cold start's population (interview / bluffer). The walk does not depend on the optimizer, so the counts repeat across optimizers.

| Problem | IBEA, 105 | IBEA, 42 | NSGA-II, 105 | NSGA-II, 42 | NSGA-III, 105 | NSGA-III, 42 |
| --- | --- | --- | --- | --- | --- | --- |
| car side | 0/0 | 0/0 | 0/0 | 0/0 | 0/0 | 0/0 |
| car side, constrained | 0/1 | 0/2 | 0/1 | 0/2 | 0/1 | 0/2 |
| crashworthiness | 0/0 | 0/0 | 0/0 | 0/0 | 0/0 | 0/0 |
| four-bar truss | 0/0 | 0/0 | 0/0 | 0/0 | 0/0 | 0/0 |
| welded beam, channel | 0/2 | 0/2 | 0/2 | 0/2 | 0/2 | 0/2 |
| welded beam, hollow | 0/2 | 0/2 | 0/2 | 0/2 | 0/2 | 0/2 |
| welded beam, Ragsdell | 0/1 | 0/1 | 0/1 | 0/1 | 0/1 | 0/1 |
| welded beam, solid | 0/1 | 0/1 | 0/1 | 0/1 | 0/1 | 0/1 |
| welded beam, tapered | 0/4 | 0/4 | 0/4 | 0/4 | 0/4 | 0/4 |
| welded beam, T-beam | 0/0 | 0/0 | 0/0 | 0/0 | 0/0 | 0/0 |
| rocket injector | 0/0 | 0/0 | 0/0 | 0/0 | 0/0 | 0/0 |
| water resources | 0/2 | 0/2 | 0/2 | 0/2 | 0/2 | 0/2 |

# 8 A Check on the Simulation: Seeding with the History

The history is data as well as experience, so we checked what the interview keeps of it. The check adds a fourth arm to the same sweep, which places the feasible designs of the history the engineer answered from directly in the initial population and fills the rest with a cold draw (Tables 12 and 13). On the six problems without welded beams the interview beats its own data, and the seeded population is no better than a cold start: the walk places designs where the rule base expects the boundary, which a sample of past designs does not. On the welded beam variants the seeded population is better, because it is feasible from the start where the walked one is not. The interview keeps what its rules can express, and loses what they cannot.

Table 12: Seeding the initial population with the feasible designs of the history the engineer answered from, filled up with a cold draw: wins/losses over the twelve problems on $\mathrm{IGD}^+$, HV, and $\epsilon$, in that order, with the same seeds, optimizers, budget, and test as in the paper.

| Optimizer, pop. | interview vs cold | seeded vs cold | interview vs seeded |
| --- | --- | --- | --- |
| IBEA, 105 | 9/1, 8/1, 8/1 | 7/2, 7/2, 6/2 | 6/3, 6/3, 5/4 |
| IBEA, 42 | 5/1, 6/1, 3/1 | 6/1, 6/1, 6/1 | 5/4, 5/4, 3/3 |
| NSGA-II, 105 | 9/1, 8/1, 8/1 | 4/0, 4/1, 4/1 | 6/3, 6/3, 6/3 |
| NSGA-II, 42 | 8/1, 7/1, 5/1 | 7/1, 6/1, 6/1 | 5/4, 6/4, 3/3 |
| NSGA-III, 105 | 10/0, 10/0, 8/1 | 7/1, 7/1, 7/1 | 7/2, 7/1, 7/2 |
| NSGA-III, 42 | 7/1, 7/1, 6/1 | 5/1, 5/1, 5/1 | 4/3, 5/3, 4/4 |

Table 13: The seeding check per problem: medians over seeds of the feasible share of the first generation and of the final $\mathrm{IGD}^+$, for the cold, interview, and seeded arms in that order.

| Optimizer, pop. | Problem | Feasible share, gen. 1 | Final $\mathrm{IGD}^+$ |
| --- | --- | --- | --- |
| IBEA, 105 | car side | 1.00 / 1.00 / 1.00 | 0.054 / 0.032 / 0.059 |
| IBEA, 105 | car side, constrained | 0.19 / 0.43 / 0.76 | 0.073 / 0.036 / 0.063 |
| IBEA, 105 | crashworthiness | 1.00 / 1.00 / 1.00 | 0.031 / 0.015 / 0.031 |
| IBEA, 105 | four-bar truss | 1.00 / 1.00 / 1.00 | 0.010 / 0.005 / 0.012 |
| IBEA, 105 | welded beam, channel | 0.34 / 0.26 / 0.84 | 0.072 / 0.045 / 0.043 |

| Optimizer, pop. | Problem | Feasible share, gen. 1 | Final $IGD^+$ |
|---|---|---|---|
| IBEA, 105 | welded beam, hollow | 0.35 / 0.33 / 0.85 | 0.044 / 0.062 / 0.029 |
| IBEA, 105 | welded beam, Ragsdell | 0.32 / 0.18 / 0.83 | 0.037 / 0.016 / 0.021 |
| IBEA, 105 | welded beam, solid | 0.36 / 0.27 / 0.85 | 0.020 / 0.011 / 0.016 |
| IBEA, 105 | welded beam, tapered | 0.07 / 0.17 / 0.70 | 0.287 / 0.173 / 0.127 |
| IBEA, 105 | welded beam, T-beam | 0.14 / 0.15 / 0.74 | 0.038 / 0.042 / 0.020 |
| IBEA, 105 | rocket injector | 1.00 / 1.00 / 1.00 | 0.024 / 0.018 / 0.024 |
| IBEA, 105 | water resources | 0.90 / 0.57 / 0.98 | 0.030 / 0.027 / 0.030 |
| IBEA, 42 | car side | 1.00 / 1.00 / 1.00 | 0.050 / 0.039 / 0.060 |
| IBEA, 42 | car side, constrained | 0.16 / 0.39 / 1.00 | 0.059 / 0.043 / 0.056 |
| IBEA, 42 | crashworthiness | 1.00 / 1.00 / 1.00 | 0.021 / 0.018 / 0.023 |
| IBEA, 42 | four-bar truss | 1.00 / 1.00 / 1.00 | 0.010 / 0.007 / 0.011 |
| IBEA, 42 | welded beam, channel | 0.31 / 0.24 / 1.00 | 0.026 / 0.033 / 0.017 |
| IBEA, 42 | welded beam, hollow | 0.33 / 0.31 / 1.00 | 0.033 / 0.076 / 0.022 |
| IBEA, 42 | welded beam, Ragsdell | 0.27 / 0.15 / 1.00 | 0.017 / 0.015 / 0.013 |
| IBEA, 42 | welded beam, solid | 0.31 / 0.31 / 1.00 | 0.013 / 0.007 / 0.008 |
| IBEA, 42 | welded beam, tapered | 0.05 / 0.18 / 1.00 | 0.180 / 0.115 / 0.049 |
| IBEA, 42 | welded beam, T-beam | 0.12 / 0.13 / 1.00 | 0.020 / 0.022 / 0.013 |
| IBEA, 42 | rocket injector | 1.00 / 1.00 / 1.00 | 0.026 / 0.025 / 0.026 |
| IBEA, 42 | water resources | 0.91 / 0.57 / 1.00 | 0.055 / 0.054 / 0.053 |
| NSGA-II, 105 | car side | 1.00 / 1.00 / 1.00 | 0.077 / 0.052 / 0.084 |
| NSGA-II, 105 | car side, constrained | 0.19 / 0.43 / 0.76 | 0.096 / 0.056 / 0.088 |
| NSGA-II, 105 | crashworthiness | 1.00 / 1.00 / 1.00 | 0.037 / 0.018 / 0.036 |
| NSGA-II, 105 | four-bar truss | 1.00 / 1.00 / 1.00 | 0.012 / 0.006 / 0.013 |
| NSGA-II, 105 | welded beam, channel | 0.34 / 0.26 / 0.84 | 0.062 / 0.043 / 0.041 |
| NSGA-II, 105 | welded beam, hollow | 0.35 / 0.33 / 0.85 | 0.042 / 0.065 / 0.038 |
| NSGA-II, 105 | welded beam, Ragsdell | 0.32 / 0.18 / 0.83 | 0.037 / 0.023 / 0.026 |
| NSGA-II, 105 | welded beam, solid | 0.36 / 0.27 / 0.85 | 0.020 / 0.012 / 0.016 |
| NSGA-II, 105 | welded beam, tapered | 0.07 / 0.17 / 0.70 | 0.286 / 0.182 / 0.136 |
| NSGA-II, 105 | welded beam, T-beam | 0.14 / 0.15 / 0.74 | 0.044 / 0.062 / 0.024 |
| NSGA-II, 105 | rocket injector | 1.00 / 1.00 / 1.00 | 0.040 / 0.030 / 0.040 |
| NSGA-II, 105 | water resources | 0.90 / 0.57 / 0.98 | 0.071 / 0.045 / 0.070 |
| NSGA-II, 42 | car side | 1.00 / 1.00 / 1.00 | 0.077 / 0.073 / 0.091 |
| NSGA-II, 42 | car side, constrained | 0.16 / 0.39 / 1.00 | 0.098 / 0.075 / 0.099 |
| NSGA-II, 42 | crashworthiness | 1.00 / 1.00 / 1.00 | 0.032 / 0.026 / 0.033 |
| NSGA-II, 42 | four-bar truss | 1.00 / 1.00 / 1.00 | 0.013 / 0.012 / 0.014 |
| NSGA-II, 42 | welded beam, channel | 0.31 / 0.24 / 1.00 | 0.032 / 0.030 / 0.022 |
| NSGA-II, 42 | welded beam, hollow | 0.33 / 0.31 / 1.00 | 0.046 / 0.058 / 0.026 |
| NSGA-II, 42 | welded beam, Ragsdell | 0.27 / 0.15 / 1.00 | 0.022 / 0.015 / 0.014 |
| NSGA-II, 42 | welded beam, solid | 0.31 / 0.31 / 1.00 | 0.013 / 0.011 / 0.010 |
| NSGA-II, 42 | welded beam, tapered | 0.05 / 0.18 / 1.00 | 0.139 / 0.124 / 0.064 |
| NSGA-II, 42 | welded beam, T-beam | 0.12 / 0.13 / 1.00 | 0.031 / 0.023 / 0.017 |
| NSGA-II, 42 | rocket injector | 1.00 / 1.00 / 1.00 | 0.056 / 0.052 / 0.055 |
| NSGA-II, 42 | water resources | 0.91 / 0.57 / 1.00 | 0.124 / 0.106 / 0.112 |
| NSGA-III, 105 | car side | 1.00 / 1.00 / 1.00 | 0.072 / 0.044 / 0.081 |
| NSGA-III, 105 | car side, constrained | 0.19 / 0.43 / 0.76 | 0.104 / 0.047 / 0.088 |
| NSGA-III, 105 | crashworthiness | 1.00 / 1.00 / 1.00 | 0.046 / 0.019 / 0.043 |
| NSGA-III, 105 | four-bar truss | 1.00 / 1.00 / 1.00 | 0.015 / 0.006 / 0.017 |
| NSGA-III, 105 | welded beam, channel | 0.34 / 0.26 / 0.84 | 0.082 / 0.064 / 0.058 |
| NSGA-III, 105 | welded beam, hollow | 0.35 / 0.33 / 0.85 | 0.062 / 0.071 / 0.047 |
| NSGA-III, 105 | welded beam, Ragsdell | 0.32 / 0.18 / 0.83 | 0.053 / 0.028 / 0.031 |
| NSGA-III, 105 | welded beam, solid | 0.36 / 0.27 / 0.85 | 0.044 / 0.015 / 0.022 |
| NSGA-III, 105 | welded beam, tapered | 0.07 / 0.17 / 0.70 | 0.389 / 0.199 / 0.185 |
| NSGA-III, 105 | welded beam, T-beam | 0.14 / 0.15 / 0.74 | 0.057 / 0.044 / 0.035 |
| NSGA-III, 105 | rocket injector | 1.00 / 1.00 / 1.00 | 0.035 / 0.024 / 0.035 |
| NSGA-III, 105 | water resources | 0.90 / 0.57 / 0.98 | 0.058 / 0.047 / 0.058 |
| NSGA-III, 42 | car side | 1.00 / 1.00 / 1.00 | 0.071 / 0.058 / 0.083 |
| NSGA-III, 42 | car side, constrained | 0.16 / 0.39 / 1.00 | 0.087 / 0.061 / 0.088 |
| NSGA-III, 42 | crashworthiness | 1.00 / 1.00 / 1.00 | 0.036 / 0.029 / 0.035 |
| NSGA-III, 42 | four-bar truss | 1.00 / 1.00 / 1.00 | 0.014 / 0.009 / 0.015 |
| NSGA-III, 42 | welded beam, channel | 0.31 / 0.24 / 1.00 | 0.035 / 0.033 / 0.026 |
| NSGA-III, 42 | welded beam, hollow | 0.33 / 0.31 / 1.00 | 0.055 / 0.057 / 0.029 |
| NSGA-III, 42 | welded beam, Ragsdell | 0.27 / 0.15 / 1.00 | 0.030 / 0.017 / 0.018 |
| NSGA-III, 42 | welded beam, solid | 0.31 / 0.31 / 1.00 | 0.017 / 0.009 / 0.013 |
| NSGA-III, 42 | welded beam, tapered | 0.05 / 0.18 / 1.00 | 0.231 / 0.111 / 0.090 |
| NSGA-III, 42 | welded beam, T-beam | 0.12 / 0.13 / 1.00 | 0.039 / 0.028 / 0.019 |
| NSGA-III, 42 | rocket injector | 1.00 / 1.00 / 1.00 | 0.046 / 0.042 / 0.048 |
| NSGA-III, 42 | water resources | 0.91 / 0.57 / 1.00 | 0.086 / 0.087 / 0.085 |

# 9 The Welded T-Beam in Full

The paper illustrates the interview with the welded T-beam [6]: four variables (weld height, weld length, beam height, beam thickness), cost and deflection to be minimized, and constraints a design can fail. Table 14 gives the interview of repetition 1 as the simulated engineer answered it, and the 17 rules it became; Table 15 gives the same interview answered by the bluffer.

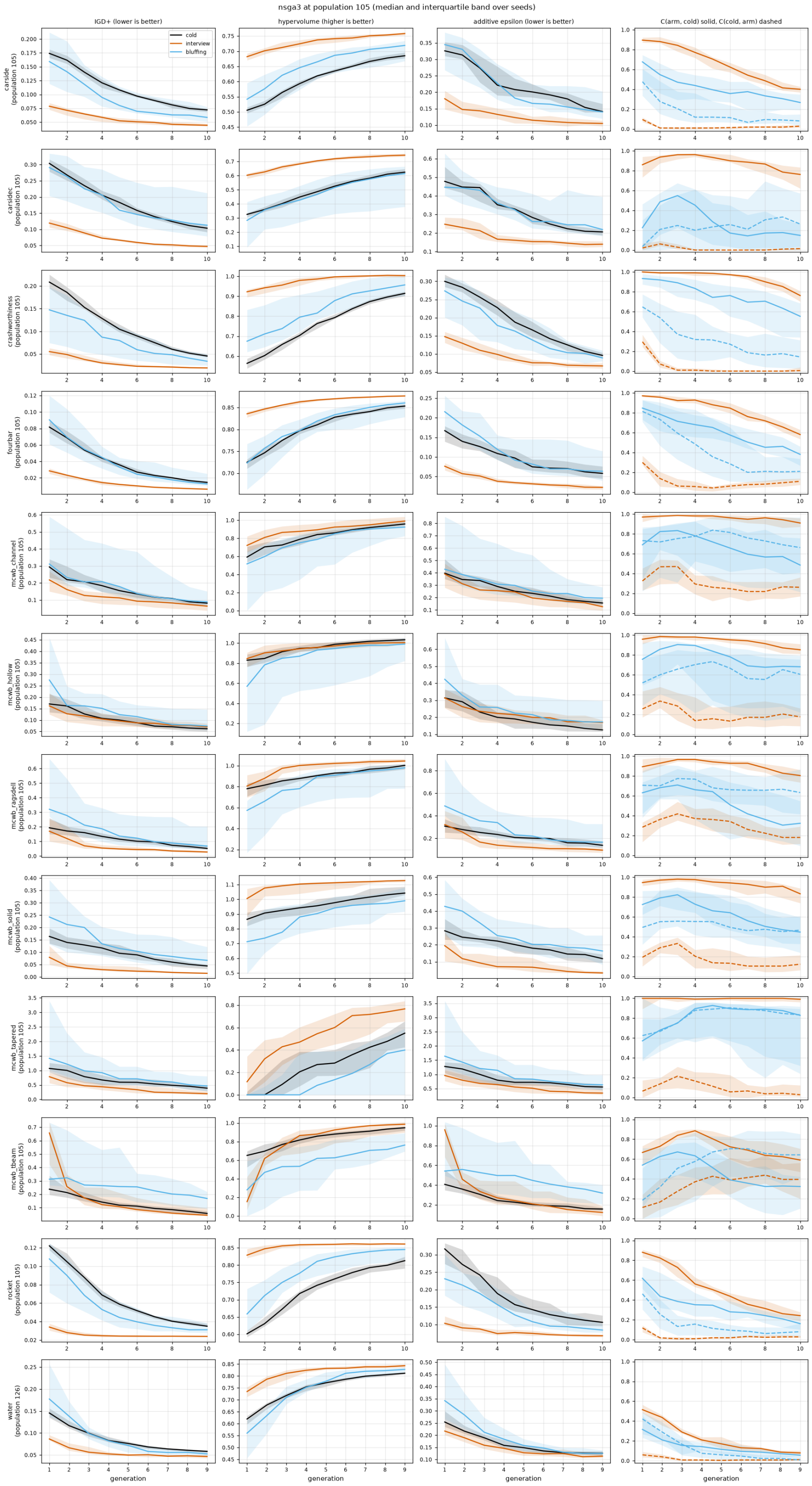


Figure 2: NSGA-III at population size 105: median and interquartile band over twenty seeds per generation of $\mathrm{IGD}^{+}$, hypervolume, and additive epsilon, and the set coverage $C(\mathrm{arm}, \mathrm{cold})$ (solid) and $C(\mathrm{cold}, \mathrm{arm})$ (dashed), for the cold start (black), the interview arm (orange), and the bluffer (blue).

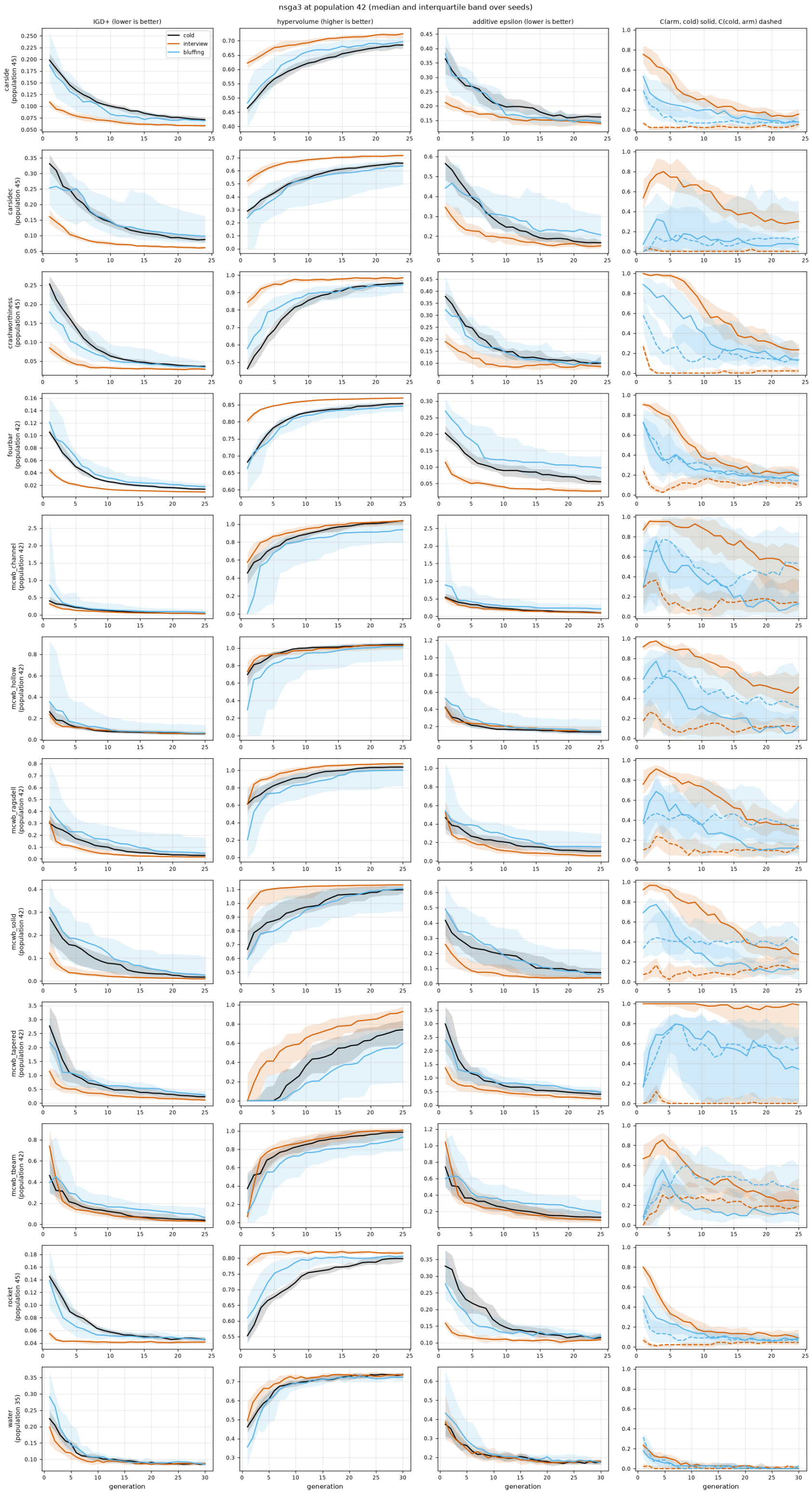


Figure 3: NSGA-III at population size 42: median and interquartile band over twenty seeds per generation of $\mathrm{IGD}^+$, hypervolume, and additive epsilon, and the set coverage $C(\mathrm{arm}, \mathrm{cold})$ (solid) and $C(\mathrm{cold}, \mathrm{arm})$ (dashed), for the cold start (black), the interview arm (orange), and the bluffer (blue).

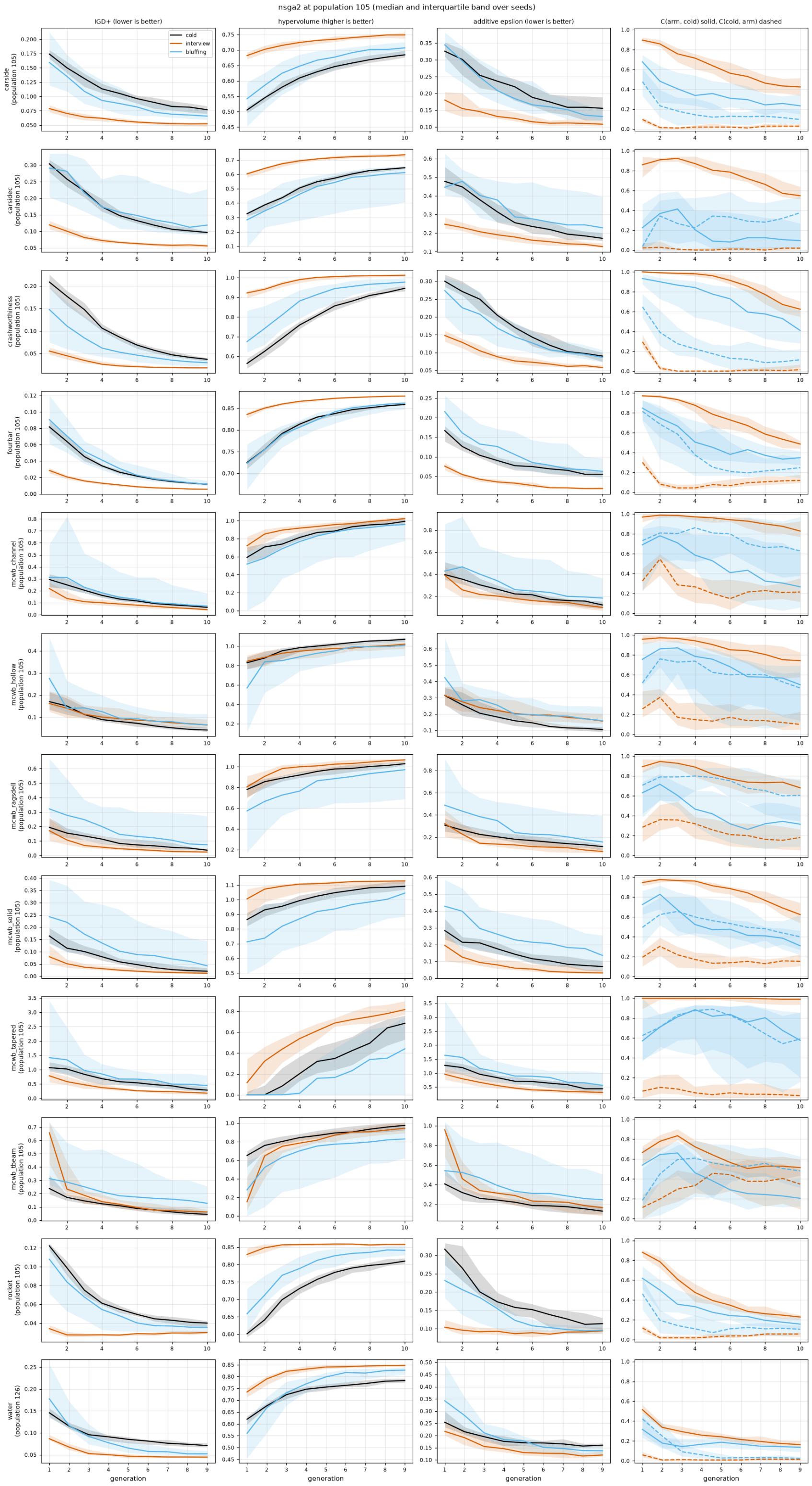


Figure 4: NSGA-II at population size 105: median and interquartile band over twenty seeds per generation of $IGD^+$, hypervolume, and additive epsilon, and the set coverage $C(\text{arm}, \text{cold})$ (solid) and $C(\text{cold}, \text{arm})$ (dashed), for the cold start (black), the interview arm (orange), and the bluffer (blue).

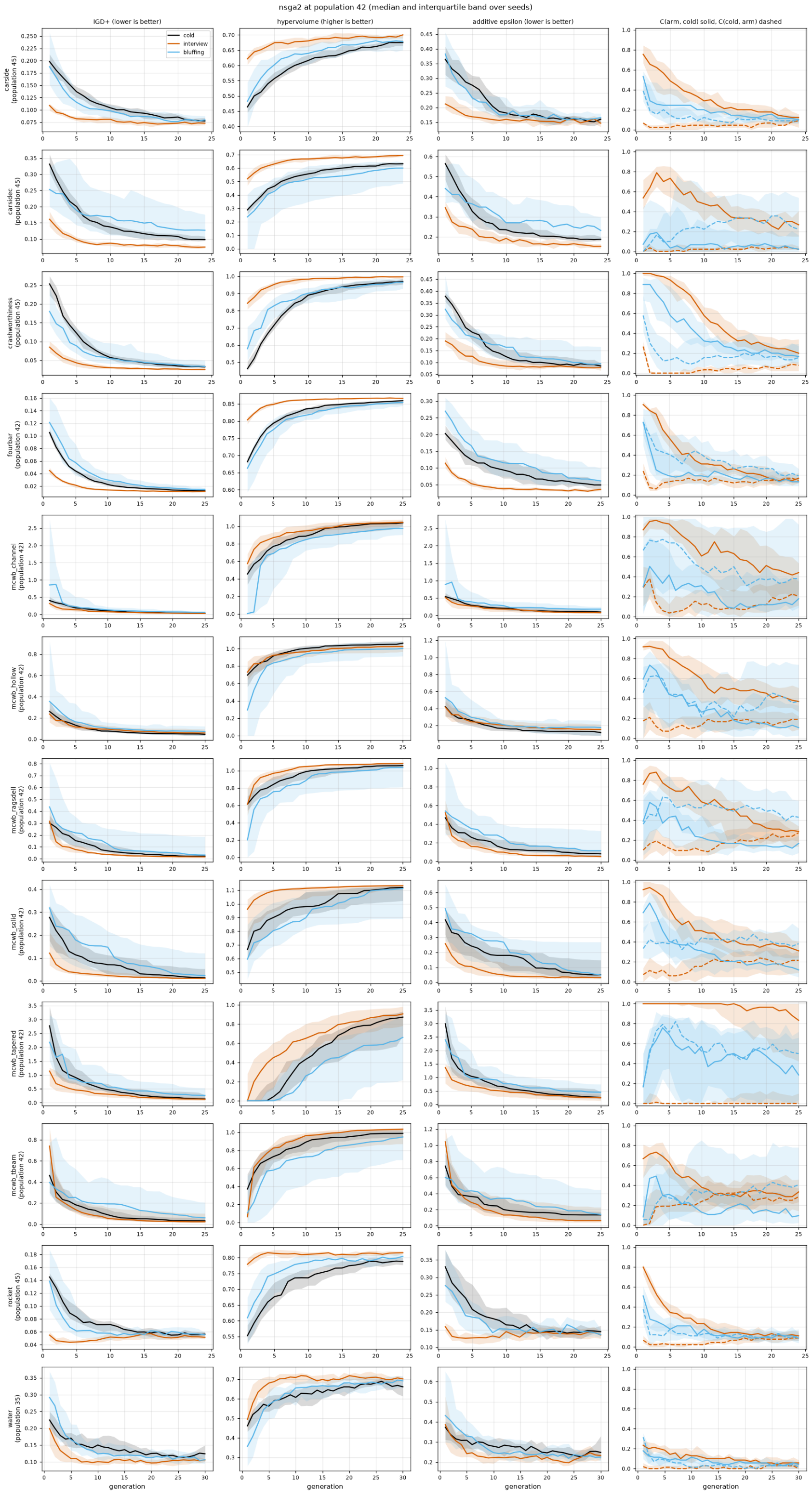


Figure 5: NSGA-II at population size 42: median and interquartile band over twenty seeds per generation of $IGD^+$, hypervolume, and additive epsilon, and the set coverage $C(\text{arm}, \text{cold})$ (solid) and $C(\text{cold}, \text{arm})$ (dashed), for the cold start (black), the interview arm (orange), and the bluffer (blue).

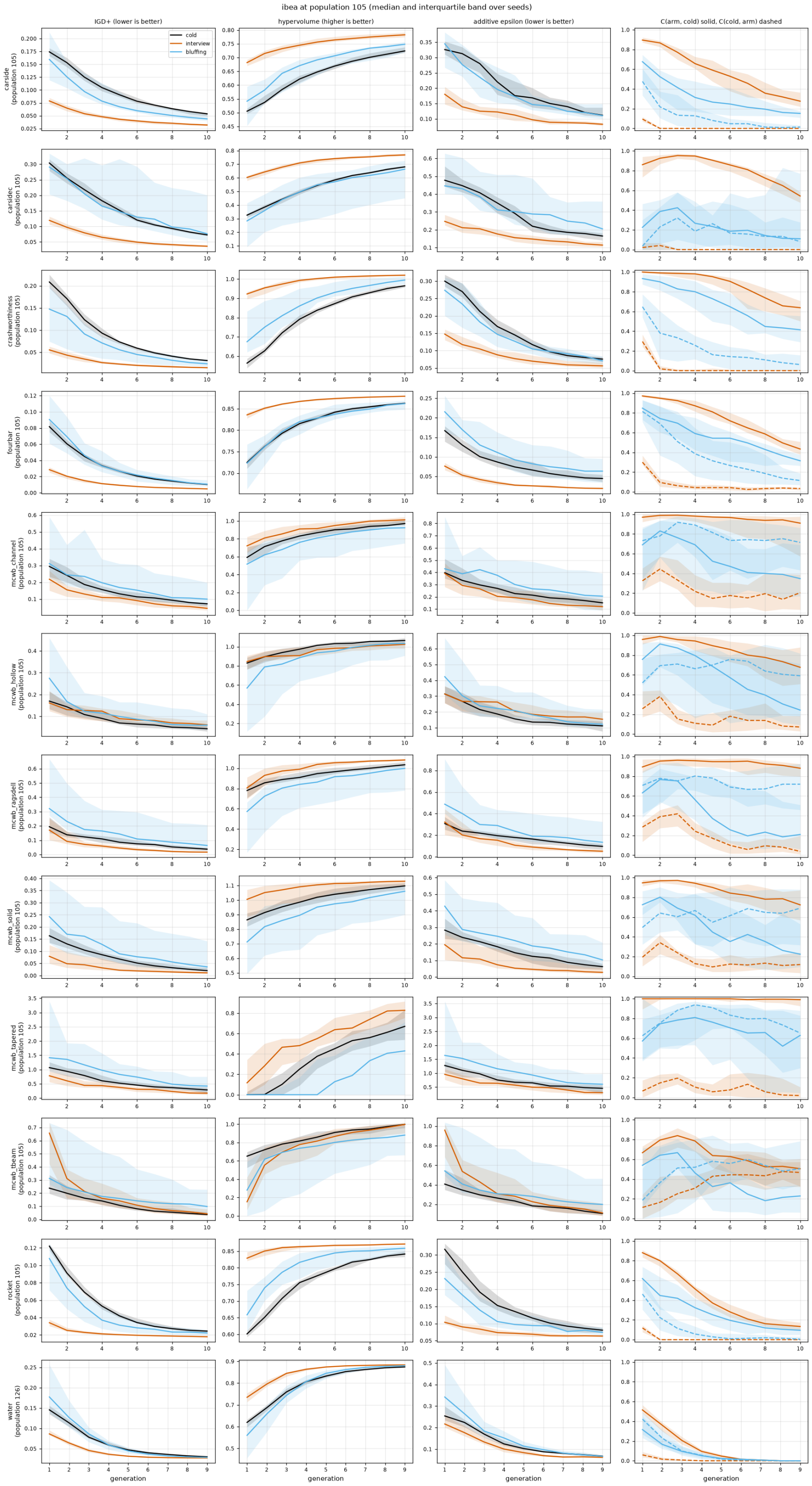


Figure 6: IBEA at population size 105: median and interquartile band over twenty seeds per generation of $\mathrm{IGD}^+$, hypervolume, and additive epsilon, and the set coverage $C(\mathrm{arm}, \mathrm{cold})$ (solid) and $C(\mathrm{cold}, \mathrm{arm})$ (dashed), for the cold start (black), the interview arm (orange), and the bluffer (blue).

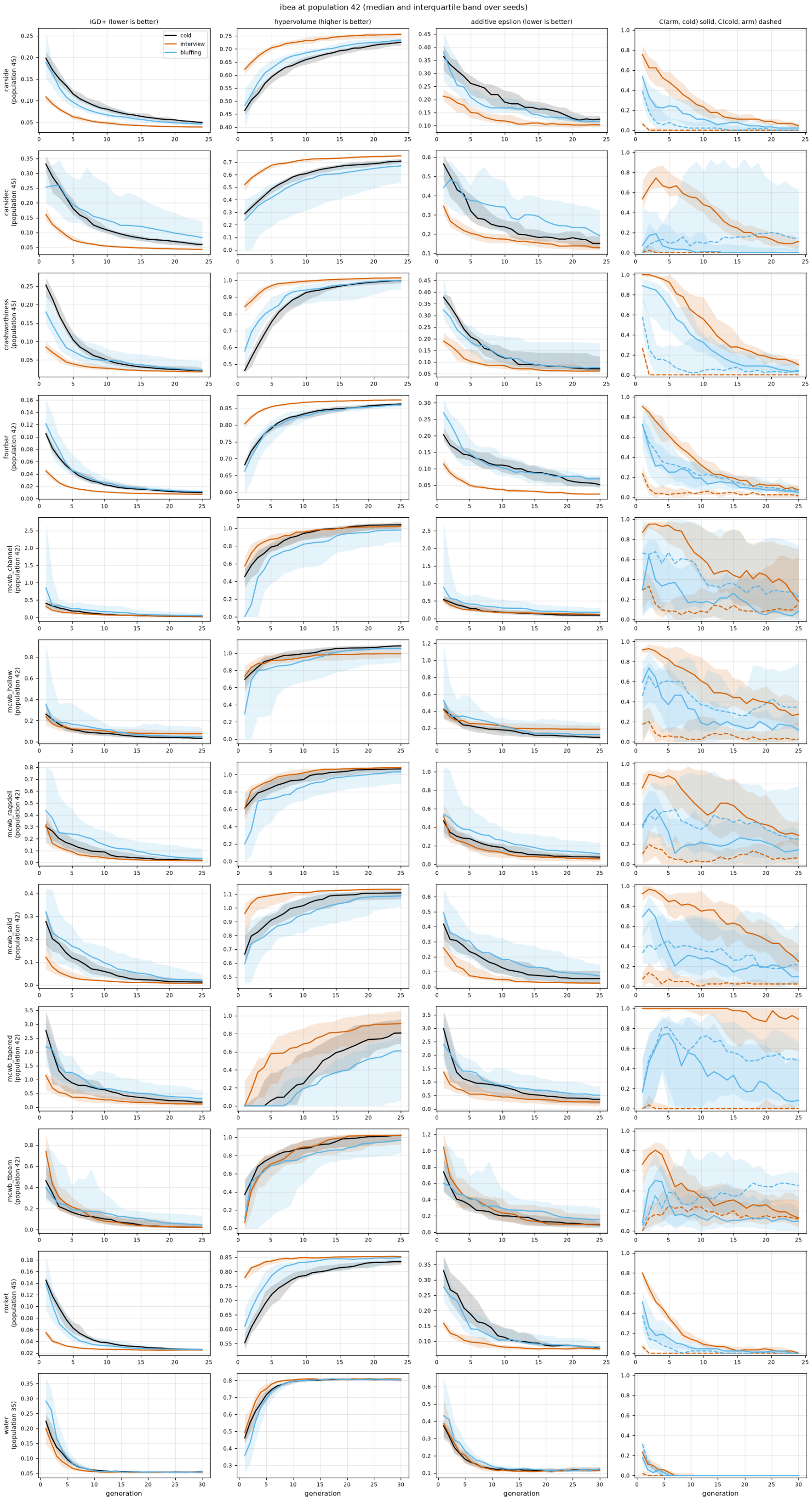


Figure 7: IBEA at population size 42: median and interquartile band over twenty seeds per generation of $IGD^{+}$, hypervolume, and additive epsilon, and the set coverage $C(\text{arm}, \text{cold})$ (solid) and $C(\text{cold}, \text{arm})$ (dashed), for the cold start (black), the interview arm (orange), and the bluffer (blue).

Table 14: The welded beam, T-beam, seed 1: the interview of the honest engineer, and the rules it became. The number in brackets is the belief on the band named; the rest is ignorance.

| | |
|---|---|
| Attempts | 100, of which 27 failed. |
| Explored | weld height 5 to 250 mm (the whole range); weld length 10 to 300 mm (the whole range); beam height 10 to 250 mm (the whole range); beam thickness 5 to 250 mm (the whole range). |
| Scale | cost low below 133, middling to 194, high above; deflection low below 0.0578 mm, middling to 0.134 mm, high above. |
| Ballpark | cost middling; deflection middling. |
| Single effects | weld height: cost up (always), deflection down (sometimes), failure up (usually); weld length: deflection up (sometimes); beam height: cost up (sometimes), deflection down (sometimes), failure down (usually); beam thickness: cost up (usually), deflection down (always). |
| Repair | weld height, then beam height. |
| Surprises | low weld length and low beam height: failure high; low beam height and typical beam thickness: deflection low, failure high; high weld height and low beam height: deflection low, failure high; low weld length and typical beam height: failure low; high weld height and low weld length: failure high. |
| Rules | 17: 12 with one condition, 5 with two. |
| | If weld height is low: cost low (1.0), deflection high (0.4), failure low (0.7). |
| | If weld height is typical: cost middling (1.0), deflection middling (0.4), failure middling (0.7). |
| | If weld height is high: cost high (1.0), deflection low (0.4), failure high (0.7). |
| | If weld length is low: deflection low (0.4). |
| | If weld length is typical: deflection middling (0.4). |
| | If weld length is high: deflection high (0.4). |
| | If beam height is low: cost low (0.4), deflection high (0.4), failure high (0.6). |
| | If beam height is typical: cost middling (0.4), deflection middling (0.4), failure middling (0.6). |
| | If beam height is high: cost high (0.4), deflection low (0.4), failure low (0.6). |
| | If beam thickness is low: cost low (0.7), deflection high (1.0). |
| | If beam thickness is typical: cost middling (0.7), deflection middling (1.0). |
| | If beam thickness is high: cost high (0.7), deflection low (1.0). |
| | If weld length is low and beam height is low: failure high (0.7). |
| | If beam height is low and beam thickness is typical: deflection low (0.7), failure high (0.7). |
| | If weld height is high and beam height is low: deflection low (0.7), failure high (0.7). |
| | If weld length is low and beam height is typical: failure low (1.0). |
| | If weld height is high and weld length is low: failure high (0.7). |

Table 15: The welded beam, T-beam, seed 1: the interview of the bluffer, answering the same interview at random, and the rules it became. The number in brackets is the belief on the band named; the rest is ignorance.

| | |
|---|---|
| Attempts | 100, of which 27 failed. |
| Explored | weld height 5 to 250 mm (the whole range); weld length 10 to 300 mm (the whole range); beam height 10 to 250 mm (the whole range); beam thickness 5 to 250 mm (the whole range). |
| Scale | cost low below 133, middling to 194, high above; deflection low below 0.0578 mm, middling to 0.134 mm, high above. |
| Ballpark | cost high; deflection middling. |
| Single effects | weld height: cost down (always), deflection up (sometimes), failure down (sometimes); weld length: deflection up (always); beam height: cost down (sometimes), deflection down (sometimes), failure up (usually); beam thickness: cost up (sometimes), deflection down (sometimes). |
| Repair | beam height, then weld height. |
| Surprises | low weld length and low beam height: failure high; low beam height and typical beam thickness: deflection middling, failure high; high weld height and low weld length: failure low; high weld height and low beam height: deflection middling, failure middling; high weld height and high beam thickness: deflection middling, failure high. |
| Rules | 17: 12 with one condition, 5 with two. |
| | If weld height is low: cost high (1.0), deflection low (0.4), failure high (0.4). |
| | If weld height is typical: cost high (1.0), deflection middling (0.4), failure middling (0.4). |
| | If weld height is high: cost middling (1.0), deflection high (0.4), failure low (0.4). |
| | If weld length is low: deflection low (1.0). |
| | If weld length is typical: deflection middling (1.0). |
| | If weld length is high: deflection high (1.0). |
| | If beam height is low: cost high (0.4), deflection high (0.4), failure low (0.7). |
| | If beam height is typical: cost high (0.4), deflection middling (0.4), failure middling (0.7). |
| | If beam height is high: cost middling (0.4), deflection low (0.4), failure high (0.7). |
| | If beam thickness is low: cost middling (0.4), deflection high (0.4). |
| | If beam thickness is typical: cost high (0.4), deflection middling (0.4). |
| | If beam thickness is high: cost high (0.4), deflection low (0.4). |
| | If weld length is low and beam height is low: failure high (0.7). |
| | If beam height is low and beam thickness is typical: deflection middling (0.7), failure high (0.7). |
| | If weld height is high and weld length is low: failure low (0.7). |
| | If weld height is high and beam height is low: deflection middling (0.7), failure middling (0.7). |
| | If weld height is high and beam thickness is high: deflection middling (0.7), failure high (0.7). |

## 9.1 Reading the Final Population Back

After the search, the same rule base reads the final population back to the engineer, here the final population of NSGA-III at population size 105 after 1050 evaluations, following the four types of explanation of Kamath and Liu [5] as adapted by Misitano and Miettinen [11]: where the good designs are (global), which stated effects hold among them (global, with example-based support), what the rule base expected of individual designs (local), and one design against the one the engineer's knowledge would have built (contrastive). We read the final population because it is what the optimizer hands over; its non-dominated subset, or every design evaluated during the run, could be read in the same way. The correlations are associations among the good designs, not effects: over the engineer's history a correlation reads as an effect, while along a front it reads as a trade-off among designs worth building.

105 feasible final designs; 4 variables; 17 rules from the interview.

**Where the good designs are.**

| variable | range of the model | good designs |
|---|---|---|
| weld height | 5 to 250 mm | 16.5 to 101 mm |
| weld length | 10 to 300 mm | 10 to 120 mm |
| beam height | 10 to 250 mm | 126 to 250 mm |
| beam thickness | 5 to 250 mm | 43.3 to 150 mm |

**Which stated effects hold among the good designs.**

| the engineer said | how often | among the final designs | agree | contradict | verdict |
|---|---|---|---|---|---|
| beam height lowers deflection | sometimes | −0.84 | 81% | 19% | held |
| beam height raises cost | sometimes | 0.80 | 79% | 21% | held |
| beam thickness raises cost | usually | 0.69 | 67% | 33% | held |
| beam thickness lowers deflection | always | −0.66 | 65% | 35% | held |
| weld height raises cost | always | 0.36 | 56% | 44% | held |
| weld height lowers deflection | sometimes | −0.32 | 50% | 50% | held |
| weld length raises deflection | sometimes | 0.27 | 67% | 33% | held |

Honest engineer: 7 held, 0 reversed, 0 vanished. Bluffer, the same interview answered at random: 4 held, 3 reversed, 0 vanished.

**What the rule base expected of three designs.**

> weld height low, weld length low, beam height typical, beam thickness low: cost expected low, is low; deflection expected middling, is high; expected to fail: no.
>
> weld height low, weld length low, beam height high, beam thickness typical: cost expected middling, is low; deflection expected middling, is middling; expected to fail: no.
>
> weld height low, weld length low, beam height high, beam thickness high: cost expected middling, is high; deflection expected low, is low; expected to fail: no.

Expected band matched the outcome on cost 43 of 105; deflection 35 of 105; designs expected to fail but feasible: 0.

**One design against the one the engineer would have built.** 0% of the seeds survived the run unchanged; the median design moved 0.21 on the unit cube. The pair that moved most:

> Your knowledge would have built: weld height 5 mm, weld length 18.3 mm, beam height 189 mm, beam thickness 51.9 mm. You expected it to be buildable; it was not.
> The optimiser arrived at: weld height 94.2 mm, weld length 13.4 mm, beam height 249 mm, beam thickness 110 mm, at cost 145, deflection 3.98e-05.
> weld height up by 89.2 mm: you said cost goes up (always); it went up.
> weld height up by 89.2 mm: you said deflection goes down (sometimes); it went down.
> beam height up by 60.6 mm: you said cost goes up (sometimes); it went up.
> beam height up by 60.6 mm: you said deflection goes down (sometimes); it went down.
> beam thickness up by 57.8 mm: you said cost goes up (usually); it went up.
> beam thickness up by 57.8 mm: you said deflection goes down (always); it went down.

The correlation among the final designs is the rank correlation of the variable and the output over the feasible final designs, the same statistic the simulated engineer answered from over their own history. Over the history it reads as an effect; along the front it reads as a trade-off among designs worth building. The words always, usually and sometimes are the rule base's belief masses 1.0, 0.7 and 0.4; the simulated engineer says always from a rank correlation of 0.6, usually from 0.35, and sometimes down to 0.15, below which no effect is claimed.

# 10 Reproducing the Results

The code and the workflow are released [8]. The workflow runs every cell of the sweep, the check, and the exhibits of the paper and of this document with Snakemake, in an environment that pins DESDEO v2.8.0 and `desdeo-brb` v1.1.0 [9]. The repetition seeds are derived from one base seed, so that the three arms of a repetition share the optimizer's random seeds; the reference fronts are stored with the code.


\bookmark[page=16,level=1]{Supplementary Material}
\bookmark[page=16,level=2]{1 The Idea in Brief}
\bookmark[page=17,level=2]{2 The Belief Rule Base}
\bookmark[page=17,level=3]{2.1 From Answers to Rules}
\bookmark[page=17,level=3]{2.2 How the Rule Base Reads a Design}
\bookmark[page=18,level=2]{3 The Walk}
\bookmark[page=19,level=2]{4 Settings and How They Were Chosen}
\bookmark[page=21,level=2]{5 The Simulated Engineer}
\bookmark[page=21,level=2]{6 Problems and Reference Fronts}
\bookmark[page=22,level=2]{7 Complete Results}
\bookmark[page=25,level=2]{8 A Check on the Simulation: Seeding with the History}
\bookmark[page=26,level=2]{9 The Welded T-Beam in Full}
\bookmark[page=34,level=3]{9.1 Reading the Final Population Back}
\bookmark[page=35,level=2]{10 Reproducing the Results}

\end{document}